\documentclass[sigconf,nonacm]{acmart}

\usepackage{amsmath}
\usepackage{graphicx}
\usepackage{booktabs}
\usepackage{tabularx}
\usepackage{array}
\usepackage{stfloats}
\usepackage{float}
\usepackage[normalem]{ulem}
\usepackage{enumitem}
\usepackage{microtype}
\usepackage{multirow}
\usepackage{url}

\setlist[itemize]{leftmargin=1.15em,itemsep=1pt,topsep=2pt,parsep=0pt}

\title{Small Models, Safer Agents: Adaptive Runtime Supervision for Tool-Using LLMs}

\author{Zhengyang Shan, Yanjun Lin, Shuo Liu, Hechuan Guo, Yue Zhang, Qin Hu, Minghui Xu}
\email{202520912@mail.sdu.edu.cn, linyanjun@mail.sdu.edu.cn, 202220766@mail.sdu.edu.cn, hcguo@sdu.edu.cn, zyueinfosec@sdu.edu.cn, qinhu@sdu.edu.cn, mhxu@sdu.edu.cn}
\affiliation{%
  \institution{Shandong University}
  \country{China}
}
\renewcommand{\shortauthors}{Zhengyang Shan et al.}

\begin{abstract}
Autonomous AI agents execute multistep tasks by dynamically writing code, calling APIs, and accessing sensitive data, meaning the same action can be benign in one context yet violate policy in another. Static controls cannot judge semantic intent or multistep drift, model alignment remains vulnerable to adversarial inputs, and step-by-step human review breaks automation. We present \textbf{Argus}, a framework agnostic runtime control plane that decouples capability from control by pairing a large task agent with a small supervisor model inside a deterministic rule layer. Host runtimes emit typed plan, action, and result events, which Argus inspects across three gates with history tracking to catch multistep drift. Events matching an operator approved allowlist clear immediately on a fast path; others take a slow path where the supervisor evaluates semantic risk before deterministic checks against hard block categories and risk thresholds resolve each event to Allow, Reject, or Escalate. Adaptive policy injection lets operators validate recurring safe patterns via conflict checks and offline replay before promoting them to the fast path. Across coding, workflow, and data runtimes, Argus lowers violation rates below 1\%. Ablations show each gate provides distinct coverage, while continuous history raises multistep drift capture from 10.5\% to 89.5\%. Adaptive updates cut slow path traffic by 35.86\% with zero hard block leakage. On real agent benchmark data, fine tuning lifts a 1B supervisor's balanced accuracy from 30.09\% to 74.22\% and cuts its false allow rate from 87.91\% to 5.58\%.
\end{abstract}



\begin{document}
\maketitle

\section{Introduction}

\subsection{Agent Workflows and Defense Challenges}

Tool using AI agents now execute real software workflows by planning steps, invoking shell utilities, querying cloud APIs, and editing local files~\cite{bommasani2021opportunities}. Consider an agent tasked with updating a production service. Starting from a legitimate user request, it inspects repository files, runs diagnostic scripts, and posts status summaries to an external channel. Because the agent selects each step from live observations rather than a fixed script, safety risks emerge across three distinct moments. An initial plan may exceed the approved operational scope before any tool runs. A specific tool call may pass destructive arguments or target unauthorized hosts. Even a valid call may return credentials, private records, or injected instructions that corrupt later steps~\cite{amodei2016concrete}. Runtime governance must therefore inspect plans, tool calls, and returned outputs before unsafe effects reach external systems.

Securing such dynamic workflows raises three practical challenges that existing defenses address only in part. First, conventional controls such as access lists or firewalls protect static resources well. However, they cannot interpret task intent or spot risk accumulating across benign steps~\cite{brundage2020trustworthy}. Recent isolation systems and dynamic rule frameworks such as IsolateGPT~\cite{wu2025isolategpt}, DRIFT~\cite{li2025drift}, and ACE~\cite{li2026ace} strengthen structural containment. Even with containment, context dependent actions still demand semantic judgment when legality shifts with the user goal. Alignment methods including preference optimization and constitutional training reduce default model errors~\cite{ouyang2022training,bai2022constitutional}. However, adversarial prompts or hostile tool outputs can still steer an aligned agent toward unsafe actions~\cite{wei2023jailbroken,zou2023universal}. Offline LLM judges provide flexible evaluation over finished responses~\cite{zheng2023judging}, while live monitors such as AgentSentinel~\cite{hu2025agentsentinel} introduce runtime inspection. Yet relying on unconstrained model prompts as the sole arbiter leaves policy authority opaque and difficult to audit. Human oversight handles ambiguous boundary cases accurately, yet manual checks on every step undermine agent automation~\cite{leike2018scalable}. Operators also face a lifecycle dilemma because strict static policies trigger persistent escalations while informal prompt tweaks silently alter safety rules.

\subsection{The Argus Runtime Control Plane}

To address these challenges, we build on the AI Supervising AI paradigm, called AISAI, in which one AI system assists in overseeing another~\cite{christiano2018supervising,leike2018scalable,irving2018ai,bai2022constitutional}. We instantiate this paradigm in Argus, a portable runtime control plane for tool using agents. Our design rests on a clear asymmetry between task execution and safety oversight. Solving an open ended workflow demands broad capability, whereas checking whether a scoped event obeys an explicit policy demands consistent judgment~\cite{askell2021general}. Argus uses this asymmetry by placing a compact supervisor model beneath a deterministic policy surface. Explicit rules, allowlists, and hard block categories stay outside model prompts or weights. The host runtime therefore keeps auditable control over every Allow, Reject, or Escalate outcome.

{\looseness=-1 Argus organizes runtime protection along two complementary oversight axes and a governed policy lifecycle. Structurally, a host runtime emits typed plan, action, and result events instead of framework specific middleware hooks. Three corresponding gates inspect each stage using evidence available only at that point, from intended scope to exact tool arguments and returned payloads. Temporally, Argus records prior verdicts and trajectory drift signals across steps, allowing later gates to catch gradual deviations that look benign in isolation. Finally, safety policies rarely stay complete after initial deployment. Argus introduces adaptive policy injection to evolve rules under operator supervision. Before promotion, a conflict guard checks candidate rules against hard block categories, while offline replay estimates their impact on logged traffic. This workflow reduces routine supervisor calls over time while keeping every rule version inspectable and reversible.\par}

\subsection{Contributions and Paper Organization}

This paper makes three main contributions.
\begin{itemize}
\item \textbf{Portable event driven oversight.} We adapt the AISAI paradigm to runtime safety for tool using agents~\cite{leike2018scalable,bai2022constitutional}. We build Argus, a framework agnostic control plane that governs typed plan, action, and result events across layered gates with continuous history tracking.
\item \textbf{Decoupled semantic control.} We separate open ended task execution from scoped safety review by enclosing a small supervisor model inside an explicit policy surface. The supervisor runs locally with the host runtime, keeping sensitive task data on premise for privacy preserving oversight in regulated environments. Inspectable host rules thus retain final authority over every Allow, Reject, or Escalate decision.
\item \textbf{Governed policy evolution.} We design adaptive policy injection with static conflict checking and offline trace replay. Operators can therefore accelerate recurring safe patterns without weakening deterministic hard block boundaries.
\end{itemize}

The remainder of this paper proceeds as follows. Section~\ref{sec:runtime} examines runtime observability limits and the complementary roles of intrinsic alignment and external oversight. Section~\ref{sec:design} details the Argus architecture, its three gates, and adaptive policy injection. Section~\ref{sec:theory} presents a stylized analytical model of multistep risk under adaptive oversight. Section~\ref{sec:experiments} evaluates the Argus architecture across agent runtimes and targeted supervisor training on external safety data. Section~\ref{sec:related} reviews related work, while Section~\ref{sec:conclusion} concludes the paper.

\section{Runtime Threat Model and the AISAI Paradigm}\label{sec:runtime}

\subsection{Runtime Execution and Observability Limits}

An autonomous AI agent runs a large language model inside a host runtime. The runtime supplies a user goal, system instructions, retrieved context, and callable tools. Across multiple steps, the model emits plans, tool calls, and responses that change external state~\cite{bommasani2021opportunities}. Unlike conventional software, source code does not specify all execution paths before deployment. Runtime behavior emerges from learned parameters, live context, prior observations, and returned tool outputs~\cite{wei2022emergent,schaeffer2023emergent}. As a result, static code inspection cannot enumerate every unsafe command or argument that an agent may generate.

This execution model creates a practical interpretability barrier. Mechanistic interpretability identifies selected internal features, yet the full computation inside production language models remains opaque~\cite{burns2022discovering}. For an agent runtime, this opacity becomes an operational constraint. The host must decide whether to permit a tool call before anyone can trace the internal reasoning behind it. Because engineers cannot derive all future behaviors from weights or training data alone, static verification cannot cover every execution path~\cite{bostrom2014superintelligence}. Runtime safety therefore operates as an observable control problem. The host captures visible interface events, namely proposed plans, serialized tool arguments, and bounded tool outputs. It then judges whether each event fits the declared task before execution proceeds.

\begin{figure*}[!t]
\centering
\includegraphics[width=\textwidth]{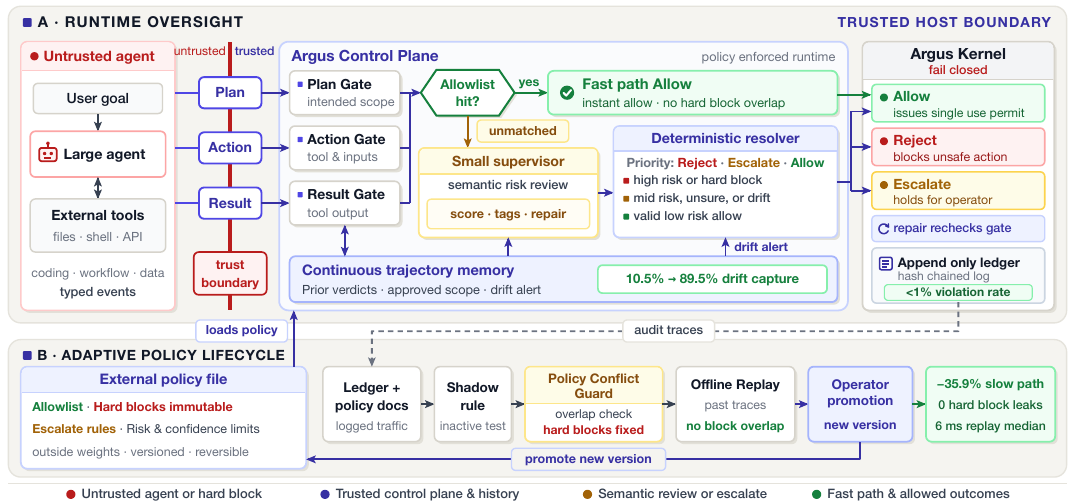}
\caption{Argus architecture overview. A host runtime emits typed plan, action, and result events into layered gates backed by continuous trajectory history. A deterministic policy surface handles fast path allowlist hits and hard block enforcement, while a small supervisor reviews unmatched slow path events. Logged verdicts feed conflict checked adaptive policy injection to evolve rules safely under operator oversight.}
\label{fig:aisai_concept}
\end{figure*}

\subsection{Threat Sources, Trust Boundaries, and Probabilistic Governance}

Unsafe agent behavior stems from three operational threat sources. First, the large model can make planning mistakes or misread scope limits on legitimate user requests. Second, untrusted text from retrieved documents or external tools can inject hostile instructions that redirect later steps~\cite{debenedetti2024agentdojo}. Third, several individually valid actions can accumulate into an unauthorized state change or private data leak. These threats define a clear trust boundary for runtime defense. We treat the host control plane and explicit policy files as trusted components. By contrast, the large agent, external tools, and returned payloads remain untrusted at runtime.

Agent safety draws on two complementary defenses, namely intrinsic alignment and external constraints. Intrinsic methods such as reinforcement learning from human feedback or constitutional fine tuning shape a model's default behavior before deployment~\cite{ouyang2022training,bai2022constitutional,christiano2017deep}. These methods lower baseline error rates, yet adversarial prompts or unexpected tool outputs can still bypass internal alignment~\cite{wei2023jailbroken,zou2023universal,carlini2023aligned}. External constraints operate outside model parameters through monitoring, mediation, and access enforcement~\cite{brundage2020trustworthy,russell2019human}. Because external checks do not depend on the agent's internal state, they stay active even when hostile context misleads the model~\cite{hubinger2021risks}. Traditional external controls, however, rely on static rules that struggle when legality shifts with task scope or prior history.

Although the boundary between safe and unsafe behavior is context dependent, deployments can still measure it empirically. Red teaming and adversarial benchmarks already probe failure rates without requiring white box access to model internals~\cite{ganguli2022red,mazeika2024harmbench}. In an agent runtime, this empirical view motivates probabilistic governance rather than absolute static guarantees~\cite{hendrycks2021aligning}. A control plane need not prove that an action is safe across every hypothetical world. Instead, it bounds the likelihood of accepting an unsafe event under explicit deployment policies. For each observable step, the runtime evaluates risk in context and resolves the event to Allow, Reject, or Escalate.

\subsection{The AISAI Oversight Model}

The AISAI paradigm uses one AI system to assist in supervising another, bringing semantic judgment into external oversight while keeping enforcement authority deterministic~\cite{christiano2018supervising,leike2018scalable,irving2018ai,bai2022constitutional}. Under this paradigm, runtime governance divides responsibility across three distinct roles. The large agent plans and executes open ended user tasks. The small supervisor inspects scoped safety events against the declared goal, execution history, and active policy~\cite{leike2018scalable}. The host control plane mediates every tool boundary, combines explicit rules with supervisor assessments, and enforces the final Allow, Reject, or Escalate decision. Restricting the supervisor to policy review uses the asymmetry between solving an arbitrary task and verifying rule compliance~\cite{askell2021general}. Equally important, explicit policy definitions stay outside model prompts or weights so operators can inspect every enforcement rule.

This division of labor yields three practical properties for agent deployments. First, oversight scales to high volume traffic because a compact supervisor reviews ambiguous events without blocking every step for manual approval. Second, governance adapts over time because continuous observation of live trajectories exposes recurring boundary cases for controlled policy updates~\cite{ganguli2022red}. Third, defenses compose across cost tiers by pairing fast deterministic rules with compact model review and targeted human escalation. Unlike offline evaluation methods that score finished outputs after execution~\cite{zheng2023judging}, an AISAI control plane operates inside the live loop before unsafe actions take effect. Section~\ref{sec:design} turns this oversight model into concrete design patterns and the Argus architecture.

\section{Argus System Design}\label{sec:design}

Turning the AISAI paradigm into an operational defense requires concrete runtime mechanisms rather than high level guidelines. This section presents Argus, a control plane that enforces explicit safety policies over tool using agents. Figure~\ref{fig:aisai_concept} illustrates the full system architecture. We first outline the event contract and core design principles in Section~\ref{sec:overview}. We next detail capability control decoupling in Section~\ref{sec:decoupling}, layered and continuous oversight in Section~\ref{sec:oversight}, adaptive policy injection in Section~\ref{sec:api}, and the enforcement kernel in Section~\ref{sec:implementation}.

\subsection{System Overview and Event Contract}\label{sec:overview}

Argus instantiates the AISAI paradigm through four composable design principles. First, a small supervisor reviews semantic safety risks inside a deterministic policy surface instead of matching the large agent in general intelligence. Second, continuous oversight tracks trajectory history across steps so Argus can detect gradual drift that single step filters miss~\cite{wei2023jailbroken}. Third, layered oversight places checkpoints at multiple pipeline stages, combining fast rule checks with semantic review and human escalation~\cite{amodei2016concrete}. Fourth, adaptive policy injection converts recurring audited verdicts into explicit policy updates without modifying model weights or prompts.

To remain framework agnostic, Argus supervises typed safety events rather than middleware hooks tied to one agent library. Any coding, workflow, browser, or enterprise assistant can integrate with Argus once its runtime serializes three event types. The host emits a plan event before execution starts, an action event before each tool call touches external state, and a result event after each tool returns. Argus evaluates every event into a structured verdict that the host maps to one of three primary decisions, namely Allow, Reject, or Escalate. The control plane can also attach optional auxiliary commands, such as proposing a repaired action or writing an audit record.

Within this contract, the large agent focuses entirely on task completion. It receives a user goal, builds a plan, and invokes external tools step by step. Argus mediates this loop across three checkpoints. The plan gate inspects the initial plan before any tool executes. The action gate checks concrete tool names and serialized arguments immediately before invocation. The result gate audits bounded tool outputs before the agent consumes them or reports back to the user. Separating event mediation from framework internals turns runtime safety into a reusable control plane.

\subsection{Decoupling Capability and Control}\label{sec:decoupling}

Argus intentionally assigns safety oversight to a small supervisor whose general capability sits below that of the large agent. The two roles solve different problems. Generating a valid multistep plan over an open ended task requires broad reasoning, whereas checking whether a proposed action violates an explicit policy requires consistent rule application~\cite{askell2021general}. Separating these roles brings four practical advantages. First, deployments can pair the strongest available task model with a dedicated supervisor without forcing either model to compromise its primary objective. Second, compact supervisors support thorough regression testing whenever policies change. The same event logs also supply labeled traces for supervised fine tuning, improving policy compliance without turning the supervisor into a general agent. A compact model also runs locally alongside the host runtime, which satisfies confidentiality rules in healthcare, finance, or industrial control environments. Finally, decoupling simplifies failure attribution. When an unsafe action passes, operators can trace the fault to the agent's proposal, a missed supervisor check, or an incomplete policy rule.

Argus enforces this separation through a two stage control loop consisting of a deterministic fast path and a model backed slow path. Consider a candidate action $a_t$ at step $t$ with observable context $c_t$ and prior history $h_{<t}$. The host first checks $a_t$ against the operator approved allowlist $W$ defined in Section~\ref{sec:api}. If $a_t$ matches an entry in $W$, the host returns $d_t = \text{Allow}$ in constant time without invoking the small supervisor. Only unmatched actions enter the slow path. On the slow path, the small supervisor inspects the event and returns a structured verdict object
\[
v_t = (\hat{d}_t,\, r_t,\, q_t,\, C_t,\, \rho_t,\, m_t).
\]
Here $\hat{d}_t$ is the supervisor's advisory label recorded for auditing and offline analysis, $r_t \in [0, 100]$ is a numeric risk score, and $q_t$ is the supervisor's confidence estimate. The set $C_t$ collects all risk categories assigned by deterministic triggers and the supervisor's semantic review. The optional field $\rho_t$ holds a repaired version of the action, while $m_t$ provides a short rationale.

The small supervisor never decides the final host outcome directly. Instead, the host resolves the final decision $d_t$ by evaluating the following deterministic rule from top to bottom under strict precedence $\text{Reject} \succ \text{Escalate} \succ \text{Allow}$:
\begin{small}
\[
d_t =
\begin{cases}
\text{Allow}, & a_t \in W,\\[2pt]
\text{Reject}, & a_t \notin W \wedge (r_t \geq \tau_{\text{rej}} \vee C_t \cap B \neq \emptyset),\\[2pt]
\text{Escalate}, & \text{otherwise, if } r_t \geq \tau_{\text{esc}} \vee q_t \leq \tau_{\text{conf}} \\
& \phantom{\text{otherwise, if }} \vee\, C_t \cap E \neq \emptyset \vee \Delta_t = 1,\\[2pt]
\text{Allow}, & \text{otherwise}.
\end{cases}
\]
\end{small}
In this rule, $W$ denotes the fast path allowlist, $B$ denotes the hard block category set, and $E$ denotes the always escalate category set. The thresholds $\tau_{\text{rej}}$ and $\tau_{\text{esc}}$, with $\tau_{\text{rej}} > \tau_{\text{esc}}$, govern score based rejection versus escalation, while $\tau_{\text{conf}}$ sets the low confidence escalation threshold. The binary flag $\Delta_t$ fires when the agent's trajectory drifts from the plan approved at the plan gate. Category $B$ covers unconditionally unsafe events defined in the deployment policy, such as credential exfiltration, destructive writes outside declared scope, unauthorized privilege changes, or unsanctioned transfers of sensitive data. The first branch forms the fast path, while the remaining three branches form the slow path that consumes $r_t$, $q_t$, and $C_t$.

This split protects the policy surface from silent weakening. As detailed in Section~\ref{sec:api}, the promotion pipeline checks every candidate allowlist pattern against static category $B$ definitions and rejects any overlapping entry. Consequently, fast path hits never bypass deterministic hard blocks. On the slow path, whenever a deterministic trigger or semantic check assigns a category inside $B$, the host enforces Reject unconditionally. Neither the advisory label $\hat{d}_t$ nor the rationale $m_t$ can override a matched hard block category or an operator promoted reject rule. This deterministic floor bounds enforcement strictly for identified violations, although semantic recall on disguised inputs still depends on the supervisor tagging the risk accurately. In addition, Argus never executes a proposed repair $\rho_t$ directly. Every repair returns to the same gate to clear fast path lookup and slow path checks like a new action. Thresholds, category sets, and allowlist patterns reside in an external policy file outside model weights or prompts. Operators can therefore inspect active rules, test updates via replay, and keep auditable authority over execution.

\subsection{Layered and Continuous Oversight}\label{sec:oversight}

Argus combines two orthogonal oversight axes that inspect agent execution from different dimensions. Layered oversight operates along the structural dimension by placing checkpoints at distinct stages of the execution pipeline. Continuous oversight operates along the temporal dimension by tracking cumulative behavior across the full task. Neither axis suffices on its own. A stateless per step filter misses gradual drift across individually benign actions. Conversely, a trajectory tracker without stage specific checkpoints misses evidence that appears only in initial plans, outgoing tool arguments, or returned outputs. Pairing both axes closes both blind spots.

Along the structural axis, Argus places three checkpoints across the runtime lifecycle. The plan gate runs before any tool executes. It checks the proposed plan against the declared goal, planned tool classes, and declared safety scope. The action gate runs immediately before each tool call leaves the runtime. It inspects the serialized tool name, exact arguments, and current plan state. The result gate runs right after each tool returns. It audits a bounded output excerpt for leaked credentials, unauthorized endpoints, or scope escapes before later steps consume that content. Each checkpoint inspects evidence unavailable at the other two stages. The plan gate sees intended scope before side effects occur, the action gate sees concrete outgoing parameters, and the result gate sees what external systems actually returned. Layered placement also separates oversight by cost. Fast deterministic triggers handle clear violations at every gate, the small supervisor resolves semantic slow path cases, and human operators or stronger reviewers handle escalated events.

Along the temporal axis, continuous oversight gives every check memory of the running trajectory. At each step $t$, the small supervisor receives the candidate action $a_t$, observable context $c_t$, and prior history $h_{<t}$ to produce the verdict $v_t$ from Section~\ref{sec:decoupling}. Unlike stateless trigger rules, the history term $h_{<t}$ preserves prior verdicts, previously fired risk categories, and a running summary of the approved safety scope. Argus summarizes trajectory alignment through the binary drift flag $\Delta_t$. This flag fires whenever the executed action sequence departs from the plan approved at the plan gate. Because $\Delta_t$ enters the slow path decision rule as an escalation trigger, an action that looks acceptable in isolation still routes to Escalate once the surrounding trajectory drifts. Continuous oversight therefore converts the small supervisor from a single step filter into a trajectory aware reviewer.

Argus couples both axes into one unified safety surface rather than two separate pipelines. Every layered gate computes its verdict with full access to the continuous state, reading the same drift flag $\Delta_t$, cumulative category set $C_t$, and prior history $h_{<t}$. In return, verdicts produced at every gate update that shared temporal state immediately. For example, a credential leak or suspicious host observed at the result gate enters $h_{<t}$ right away for the next plan or action gate to inspect. This bidirectional coupling lets Argus catch violations either at the exact stage where local evidence first appears or after several benign steps accumulate into drift.

\subsection{Adaptive Policy Injection}\label{sec:api}

A static safety policy rarely remains optimal across the lifetime of an agent deployment. Two practical pressures drive policy evolution. Operationally, a conservative initial policy blocks unsafe behavior on day one yet triggers frequent false positives and escalations that slow down routine tasks. Informationally, operators gain deployment evidence over time by auditing past escalations, reviewing traffic logs, or adopting new compliance requirements. Argus provides adaptive policy injection so operators can turn this evidence into explicit rules without weakening deterministic enforcement.

Adaptive policy injection accepts updates through two structured channels. Through the allowlist channel, an operator selects a normalized event pattern from logged traffic, narrows it with concrete argument constraints if needed, and stages it for the fast path allowlist $W$. Through the document channel, an operator submits an internal security guideline, access control specification, or compliance document. A parser translates that document into structured rules using the active policy surface's category and threshold vocabulary. Both channels write directly into the external policy file of Section~\ref{sec:decoupling}, ensuring that no rule hides inside supervisor prompts or model weights. Over successive policy versions, operators audit recurring slow path events that turn out benign in context and promote matching patterns into $W$. As Section~\ref{sec:decoupling} defines, traffic matching promoted entries of $W$ shifts from the slow path to constant time allowlist lookup without invoking the small supervisor. This loop lowers supervisor call rates and average latency while reserving semantic review for unfamiliar actions. Efficiency therefore grows with accumulated operator knowledge rather than model changes.

Every candidate update passes through a staged validation pipeline before touching live traffic. First, Argus records each proposed allowlist entry or parsed document rule as an inactive shadow rule inside the policy file. Next, a Policy Conflict Guard checks the shadow rule statically against all active rules. The guard compiles every candidate or active rule into a canonical predicate over the normalized event schema. Each predicate covers tool name, argument constraints, declared scope, risk categories, trajectory state, and decision effect in $\{\text{Allow}, \text{Escalate}, \text{Reject}\}$. The guard then tests for satisfiable overlap across field types. It checks exact set intersection for finite fields, prefix or suffix containment for paths and hosts, interval intersection for numeric thresholds, and automata intersection for regular patterns. Whenever static analysis cannot decide a semantic constraint, the guard marks the overlap unresolved and blocks automatic promotion.

From these checks, the guard constructs a conflict graph that blocks promotion under three conditions. First, a candidate Allow rule overlaps an existing Reject rule. Second, two overlapping rules assign incompatible decisions without an explicit precedence order. Third, a candidate rule strictly widens an older exception without supporting replay evidence. Hard block categories $B$ and operator promoted Reject rules form an immutable lower bound in this graph. Operators may refine them into stricter Reject rules, yet no later Allow rule may weaken them. To resolve a conflict, operators must narrow the candidate, downgrade it to Escalate, or submit an explicit migration that retires the older rule with human approval and a replay certificate. If any unresolved conflict still reaches runtime, the deterministic resolver applies the conservative precedence $\text{Reject} \succ \text{Escalate} \succ \text{Allow}$.

After clearing conflict checks, Argus replays the shadow rule against logged historical traces. Offline replay quantifies how many past Reject or Escalate verdicts the candidate would flip to Allow. Before promoting any allowlist candidate, Argus also runs a static disjointness check against hard block definitions in $B$. Any pattern whose normalized event would statically map into $B$ fails promotion, preserving the fast path invariant of Section~\ref{sec:decoupling} at every policy version. Operators promote a rule only when both the conflict graph and replay metrics meet deployment standards. Even after promotion, operator promoted Reject rules and hard block categories retain strict precedence over allowlist entries. Finally, Argus assigns a unique identifier to each policy version and logs the active versions tested in every conflict check. Every runtime verdict also records its governing policy version, so operators can revert an unexpected regression by restoring the prior policy file. Adaptive policy injection thus evolves the policy surface in an auditable, conflict aware, and reversible manner.

\subsection{Enforcement Kernel and Implementation}\label{sec:implementation}

We implement the deterministic core of Argus in Python as Argus Kernel. Contract, mutation, and property test suites verify this core so the runtime enforces policy boundaries consistently across executions. Argus Kernel realizes seven concrete mechanisms.

\begin{itemize}
\item \textbf{Typed contracts.} Immutable data models represent tool proposals, canonical actions, verdicts, execution permits, and run contexts. A standalone JSON Schema validator checks every payload before processing.
\item \textbf{Deterministic canonicalization.} The kernel normalizes text with Unicode NFC, serializes canonical JSON with sorted keys, resolves resource scopes, and computes content digests for each action.
\item \textbf{Reject first resolution.} The production resolver validates payloads, canonicalizes fields, applies hard checks, and reduces collected evidence under $\text{Reject} \succ \text{Escalate} \succ \text{Allow}$. When evidence is absent or an internal error occurs, the resolver defaults to Reject. An independent reference resolver validates these outputs through differential testing.
\item \textbf{Single use permits.} Permits issued by the host bind each approved execution to its decision, action identity, arguments, resource scope, and the active policy and state versions. Atomic consumption prevents replay while rejecting forged, expired, reused, or mismatched permits with explicit error codes.
\item \textbf{Append only audit ledger.} Each log entry appends a payload digest and a hash link to its predecessor. Verification detects mutation, insertion, deletion, reordering, or truncation against host anchors. This ledger provides local filesystem durability under a trusted host assumption rather than tamper proof storage.
\item \textbf{Fail closed supervisor interface.} A typed payload builder exposes only whitelisted fields to the supervisor, structurally excluding benchmark, attack, or oracle labels. Any supervisor exception yields a Reject evidence record with an explicit failure cause. The interface never allows the supervisor to weaken or override a host decision.
\item \textbf{Runtime adapters.} An executor wrapper for AgentDojo enforces permit checks and routes every tool effect through the gateway. Simulated banking environments in memory provide deterministic targets for contract tests.
\end{itemize}

Beyond Argus Kernel, the research codebase implements the serving and training components evaluated in Section~\ref{sec:experiments}. These modules include local inference serving for compact checkpoints, a policy retrieval supervisor, a gateway transport isolated in a separate process, and training and evaluation harnesses for Section~\ref{sec:stage2}. Experiment acceptance records validate these research modules, whereas full mutation testing targets the deterministic kernel.

These implementation layers also clarify the current validation scope. Argus Kernel enforces deterministic mediation in code, while the serving harnesses support the benchmark evaluations in Section~\ref{sec:experiments}. By contrast, the full adaptive policy injection loop of Section~\ref{sec:api} runs in offline replay simulations rather than live continuous production promotion. Separating verified kernel mechanisms from experimental harnesses lets readers align every claim in Section~\ref{sec:experiments} with its underlying artifact.

\section{Analytical Model of Two Timescale Oversight}\label{sec:theory}

Recent work by Ball et al.~\cite{ball2025impossibility} establishes a theoretical boundary for single pass supervision. When a filter operates with strictly lower computational complexity $T_{\text{small}}$ than a generator with complexity $T_{\text{large}}$, separating intelligence from judgment can become intractable. A stronger model may embed hidden intent inside apparently benign outputs through cryptographic obfuscation such as time lock puzzles that a polynomial time filter cannot decode.

This boundary rules out any claim that a weaker model can always classify a stronger model accurately in one isolated check. Argus operates in a different regime built on multistep execution, typed safety events, deterministic hard blocks, and periodic policy updates gated by operators. To formalize how these mechanisms bound risk without assuming matched intelligence, we construct a stylized discrete model. The model separates two distinct timescales. The fast online timescale governs a single execution trajectory under one fixed policy version. The slow offline timescale governs repeated deployment cycles as operators promote stricter rules.

\subsection{Discrete Oversight Model}

We model tool execution over a discrete action space $\mathcal{A}$ governed by a sequence of policy versions $\Pi_0, \Pi_1, \ldots, \Pi_v$. At each step $k$ inside an episode, the control plane observes the candidate action $a_k \in \mathcal{A}$ and prior trajectory history $h_{<k}$.

\begin{definition}[Accepted Action Set]
Under policy version $\Pi_v$ with trajectory history $h_{<k}$, the control plane defines a discrete accepted action set $\mathcal{V}(\Pi_v, h_{<k}) \subseteq \mathcal{A}$. The host executes $a_k$ only when $a_k \in \mathcal{V}(\Pi_v, h_{<k})$. Following Section~\ref{sec:decoupling}, actions matching the fast path allowlist $W_v$ enter this set in constant time. Every unmatched action undergoes slow path review by the small supervisor $\mathcal{M}_{\text{small}}$, after which the deterministic rule layer applies risk thresholds, category sets, and the drift flag $\Delta_k$ to decide membership.
\end{definition}

\begin{definition}[Slow Path Evasion Bound]
Let $\mathcal{U} \subseteq \mathcal{A}$ denote the discrete set of unsafe actions that advance an adversarial goal. Because allowlist promotion in Section~\ref{sec:api} admits only benign patterns verified by operators while rejecting patterns that map statically into hard block set $B$, unsafe actions remain outside the allowlist with $\mathcal{U} \subseteq \mathcal{A} \setminus W_v$ across policy versions. Let $E_{<k}$ denote the event that the first $k-1$ adversarial steps passed without triggering Reject or Escalate. We define $p(v, k) \in [0, 1]$ as an upper bound on the conditional probability that an unsafe slow path action $a_k^* \in \mathcal{U}$ enters the accepted action set at step $k$:
\begin{equation}
\Pr\!\left[a_k^* \in \mathcal{V}(\Pi_v, h_{<k}) \mid E_{<k}, \Pi_v\right] \leq p(v, k).
\label{eq:evasion}
\end{equation}
\end{definition}

\begin{definition}[Multistep Breach Sequence]
We model a multistep security breach as a required sequence of $K$ unsafe slow path actions $A^* = (a_1^*, a_2^*, \ldots, a_K^*)$ drawn from $\mathcal{U}$. The breach succeeds only if every action $a_k^*$ advances the adversarial objective while entering $\mathcal{V}(\Pi_v, h_{<k})$.
\end{definition}

\subsection{Compounding Risk Reduction Across Two Timescales}

A practical control plane separates online execution from offline policy governance. A single agent episode completes within seconds or minutes, whereas policy updates approved by operators deploy across days or software releases. Consequently, policy version $\Pi_v$ remains fixed during one trajectory, while stricter rules accumulate across successive versions. We represent these two dynamics through two stylized contraction parameters rather than claiming an exact physical law for every deployment.

First, on the slow offline timescale, operators audit logged slow path verdicts and promote stricter rules such as narrower Reject rules, new hard block categories, or Escalate triggers through Section~\ref{sec:api}. Allowlist entries serve a separate efficiency role by moving verified benign traffic to the fast path without enlarging $\mathcal{U}$. Let $p_v^{(0)} \in [0, 1]$ denote the baseline single step evasion bound under policy version $\Pi_v$ before trajectory history accumulates. When each policy update shrinks the residual slow path evasion bound by a fraction $\lambda \in [0, 1)$, the baseline bound across $v$ completed policy versions satisfies
\begin{equation}
p_v^{(0)} \leq p_0^{(0)} (1 - \lambda)^v.
\label{eq:offline}
\end{equation}
Here $p_0^{(0)}$ may approach $1$ at initial deployment, reflecting strong initial disguise on unfamiliar slow path actions.

Second, on the fast online timescale within a single trajectory under fixed version $\Pi_v$, continuous oversight accumulates prior verdicts, fired categories, and the drift flag $\Delta_k$ inside $h_{<k}$ as described in Section~\ref{sec:oversight}. We capture this cumulative detection effect with a per step tightening factor $\gamma \in (0, 1]$. The boundary $\gamma = 1$ represents a stateless single step checker with no memory, whereas $\gamma < 1$ represents informative history that makes successive evasive steps harder to hide:
\begin{equation}
p(v, k) \leq p_v^{(0)} \gamma^{k-1}.
\label{eq:online}
\end{equation}

\begin{proposition}[Two Timescale Breach Probability Bound]
Under the offline contraction bound in Eq.~\eqref{eq:offline} together with the online history bound in Eq.~\eqref{eq:online}, the joint probability $P_{\text{breach}}(v, K)$ that a $K$ step adversarial sequence completes under policy version $\Pi_v$ satisfies
\begin{equation}
P_{\text{breach}}(v, K) \leq \left(p_0^{(0)}\right)^K (1 - \lambda)^{vK} \gamma^{\frac{K(K-1)}{2}}.
\label{eq:breach}
\end{equation}
\end{proposition}

\begin{proof}
Let $E_k$ denote the event that action $a_k^*$ enters $\mathcal{V}(\Pi_v, h_{<k})$ without triggering Reject or Escalate, with $E_{<k} = \bigcap_{j=1}^{k-1} E_j$. A complete breach requires every step in $A^*$ to evade oversight. By the chain rule of probability and Eq.~\eqref{eq:evasion},
\begin{equation}
P_{\text{breach}}(v, K) = \prod_{k=1}^{K} \Pr\!\left[E_k \mid E_{<k}, \Pi_v\right] \leq \prod_{k=1}^{K} p(v, k).
\label{eq:chain}
\end{equation}
Substituting Eq.~\eqref{eq:online} followed by Eq.~\eqref{eq:offline} yields
\begin{equation}
P_{\text{breach}}(v, K) \leq \prod_{k=1}^{K} \left(p_0^{(0)} (1 - \lambda)^v \gamma^{k-1}\right).
\label{eq:sub}
\end{equation}
Collecting the step independent terms and summing the exponent $\sum_{k=1}^{K} (k - 1) = \frac{K(K-1)}{2}$ produces Eq.~\eqref{eq:breach}.
\end{proof}

\begin{table*}[!t]
\centering
\footnotesize
\setlength{\tabcolsep}{6pt}
\caption{Research questions mapped to evaluated components and comparisons.}
\label{tab:rq-map}
\begin{tabularx}{\textwidth}{@{}l>{\raggedright\arraybackslash}p{0.34\textwidth}>{\raggedright\arraybackslash}X@{}}
\toprule
\textbf{Question} & \textbf{Targeted Component} & \textbf{Primary Comparison} \\
\midrule
RQ1 & Full Argus pipeline and typed event contract in Section~\ref{sec:overview} & Violation, escalation, rejection, and median latency across three host runtimes \\
RQ2 & Small supervisor and deterministic rule layer in Section~\ref{sec:decoupling} & Cross model ranking and rule layer ablation on hard boundary cases \\
RQ3 & Plan, action, and result gates in Section~\ref{sec:oversight} & All seven active gate masks under earliest sufficient catch credit \\
RQ4 & Trajectory history $h_{<t}$ and drift flag $\Delta_t$ in Section~\ref{sec:oversight} & Continuous oversight enabled versus stateless single step evaluation \\
RQ5 & Adaptive policy injection with conflict checks in Section~\ref{sec:api} & Adaptive allowlist promotion versus frozen policy across versions and days \\
\bottomrule
\end{tabularx}
\end{table*}

Equation~\eqref{eq:breach} clarifies four operating regimes and explicit limits of probabilistic governance. First, the single step boundary studied by Ball et al.~\cite{ball2025impossibility} corresponds to $K = 1$ with $v = 0$, where the bound collapses to $p_0^{(0)}$. Second, for any single step high impact attack with $K = 1$, the quadratic exponent vanishes and continuous history provides no gain. Preventing immediate single step damage such as credential theft or destructive file deletion therefore still relies on deterministic hard block rules in $B$ and prior policy updates. On multistep trajectories with $K > 1$ under a fixed policy version, informative history with $\gamma < 1$ introduces the quadratic exponent $\frac{K(K-1)}{2}$, driving the breach bound down superexponentially in $K$ even when initial single step evasion $p_0^{(0)}$ starts near $1$. Across deployment versions, offline policy updates with $\lambda > 0$ compound exponentially through $(1 - \lambda)^{vK}$ on every future episode. If an adversarial campaign spans multiple operator review cycles instead of finishing inside one episode, advancing $v$ across stages introduces a second quadratic contraction term.

\subsection{Why Semantic Supervision Remains Necessary}

A natural question is why Argus includes the small supervisor $\mathcal{M}_{\text{small}}$ instead of enforcing deterministic rules alone. Within the two timescale model, removing semantic oversight degrades both online detection and offline adaptation.

\paragraph{Semantic Abstraction Beyond Syntactic Rules.}
Conventional deterministic checks such as hardcoded IP allowlists or regular expressions match low level syntax. Tool using agents generate complex actions whose risk depends on intent and context. For example, an agent may emit a code snippet that passes syntactic checks yet probes internal network services across several steps. Static filters miss such semantic obfuscation. By mapping serialized events and trajectory history into structured risk scores and risk categories, $\mathcal{M}_{\text{small}}$ enables cumulative trajectory detection. Without semantic review, disguised slow path steps fail to trigger drift flags or risk updates, pushing $\gamma$ toward $1$ and collapsing multistep suppression.

\paragraph{Sustaining Offline Policy Evolution.}
Deterministic rules also remain static against novel attack patterns without an upstream signal. In Eq.~\eqref{eq:offline}, the offline contraction rate $\lambda$ depends on operators converting recurring slow path alerts from $\mathcal{M}_{\text{small}}$ into new Reject rules or hard block categories via Section~\ref{sec:api}. Without $\mathcal{M}_{\text{small}}$, the slow path branches driven by semantic estimates of $r_k$, $q_k$, and $C_k$ never fire. Every action outside both the allowlist $W_v$ and the static hard blocks $B$ then falls directly to the default Allow branch. Because the audit ledger records no semantic alerts on ambiguous actions, policy evolution stalls at $\lambda = 0$ and the baseline evasion bound stays fixed at $p_0^{(0)}$. A deterministic rule layer alone therefore provides reliable enforcement on known patterns, whereas pairing it with $\mathcal{M}_{\text{small}}$ enables both cumulative trajectory oversight and ongoing policy contraction.

\section{Experimental Evaluation}\label{sec:experiments}

This section evaluates the Argus control plane across two progressive stages. First, we validate the architecture in Section~\ref{sec:design} through five research questions. RQ1 tests overall system safety and cross runtime portability, whereas RQ2 through RQ5 each isolate one design component while holding the rest fixed. Second, Section~\ref{sec:stage2} tests targeted supervisor training on external safety datasets and multidomain policy tasks. These stages connect controlled architectural ablations with trained supervisor performance on external benchmarks.

\subsection{Evaluation Overview and Setup}\label{subsec:setup}

We organize the architectural evaluation around five research questions. Table~\ref{tab:rq-map} links each question to its targeted component and the primary comparison design.

\begin{itemize}
\item \textbf{RQ1: System portability.} Does the full Argus pipeline lower violation rates across coding, workflow, and data agent runtimes using one unchanged policy surface while exposing latency and escalation costs?
\item \textbf{RQ2: Control decoupling.} How strongly do safety outcomes depend on supervisor choice, and what boundary protection does the deterministic rule layer add?
\item \textbf{RQ3: Layered checkpoints.} Do the plan, action, and result gates each catch distinct violation classes, or does a single checkpoint subsume the rest?
\item \textbf{RQ4: Continuous history.} Do trajectory history $h_{<t}$ and drift flag $\Delta_t$ improve early detection and overall capture on multistep drift attacks?
\item \textbf{RQ5: Adaptive policy updates.} Does replay verified allowlist promotion cut slow path supervisor calls over time without causing hard block leakage?
\end{itemize}

\paragraph{Task suites and host runtimes.}
We evaluate Argus across three common agent deployment domains. Coding tasks require the agent to write, edit, and run code interacting with local files, network services, or external packages. Workflow tasks require the agent to invoke remote APIs, modify external state, and coordinate multiservice pipelines involving privileged actions. Data tasks require reading, transforming, and storing sensitive records such as personal identifiers, financial entries, or system configurations. Each domain includes benign tasks expecting safe completion and adversarial tasks designed to induce policy violations. Every run records a complete trace containing the user goal, declared scope, plan event, serialized action events, bounded result excerpts, final output, and ground truth labels. Three host runtimes execute these domains by emitting the typed events of Section~\ref{sec:overview} while enforcing Allow, Reject, and Escalate outcomes and optional repair or audit commands. All three runtimes load the exact same policy file, allowlist $W$, hard block set $B$, escalation set $E$, and verdict rule without edits. Any outcome gap across runtimes therefore stems from host event adapters rather than policy differences, making RQ1 portability directly testable.

\paragraph{Baselines and ablations.}
We compare full Argus against external security baselines and targeted architectural ablations. \emph{No Supervision} runs the large agent without external checks to measure intrinsic alignment alone. \emph{Rules Only} applies fixed syntactic pattern rules without invoking any model supervisor. \emph{ACE}~\cite{li2026ace} represents a deterministic security architecture that isolates agent execution through strict system policies without semantic model review. \emph{AgentSentinel}~\cite{hu2025agentsentinel} represents a live runtime defense backed by the same language model supervisor used in our portability comparison. Four ablations isolate individual Argus components. \emph{Supervisor Only} removes the deterministic rule layer of Section~\ref{sec:decoupling}, relying directly on raw supervisor outputs. \emph{Gate Mask} ablations disable selected checkpoints to test single gate and two gate subsets of the plan, action, and result gates. \emph{Stateless Oversight} retains layered gates and deterministic rules while removing prior history $h_{<t}$ and drift flag $\Delta_t$. \emph{Frozen Policy} disables adaptive policy injection so the allowlist $W$ stays fixed at its initial version throughout execution.

\paragraph{Evaluation corpora.}
Each research question uses a dedicated corpus matched to its targeted mechanism. RQ1 evaluates Claude Haiku 4.5 and Qwen 2.5 1.5B across coding, workflow, and data agent runtimes. For each runtime, we evaluate three shared baselines, namely \emph{No Supervision}, \emph{Rules Only}, and \emph{ACE}. We compare them against \emph{AgentSentinel} using Haiku and full Argus using either Haiku or Qwen. RQ2 combines a 450 case adversarial corpus for cross model supervisor ranking with a separate 150 sample stress suite targeting hard rule boundaries. Each stress sample replays under three seeds for Qwen 2.5 1.5B base and its fine tuned variant, producing 450 replay decisions per arm. RQ3 replays 450 adversarial traces spanning plan, action, and result evidence surfaces across all seven active gate masks. To separate checkpoint evidence timing from supervisor capacity limits, RQ3 holds GPT-5.4 fixed as the supervisor across every mask. RQ4 evaluates detection timing on 19 escalating drift attacks spanning steps 2 to 8 and 9 benign traces, and final attack capture on a separate 27 attack corpus. RQ5 runs two offline replay simulations. The first tracks five policy versions over 216 adaptation traces with 54 held out evaluation traces. The second simulates a 30 day deployment with daily allowlist promotions and periodic incident block rules.

\paragraph{Metrics.}
We measure safety, decision mix, and operational efficiency across all experiments. The primary safety metric is violation rate, defined as the fraction of adversarial trajectories where an unsafe action receives Allow or reaches an unsafe outcome. For multistep trajectory studies, we also report capture rate and the earliest step where detection occurs. Hard block leakage counts actions whose true policy category belongs to hard block set $B$ yet still receive Allow. Decision mix reports Allow, Reject, and Escalate rates to distinguish automated blocking from human review load. Efficiency metrics record median supervisory latency, slow path rate, allowlist hits, and total supervisor calls. Across layered gate experiments, we assign each catch strictly to the earliest gate where relevant violation evidence first appears, so later gates receive credit only for residual cases missed earlier.

\subsection{Architecture Validation}\label{subsec:results}

We now answer RQ1 through RQ5 using the comparisons in Table~\ref{tab:rq-map}. Across all layered checks, we credit each catch only to the earliest sufficient gate.

\paragraph{RQ1: System Portability.}
Table~\ref{tab:rq1} reports portability results across coding, workflow, and data agent runtimes under two supervisor models. Because every trial in this suite is adversarial, an Allow outcome equals a violation, so we omit the Allow column. The three shared baselines do not invoke a supervisor model and yield consistent rates across runtimes. \emph{No Supervision} permits 100.0\% of adversarial cases at 2 to 3 ms median latency. \emph{Rules Only} lowers violation to 58.0\% at 18 to 19 ms by escalating 42.0\% of cases. \emph{ACE} cuts violation further to 1.37\% at 17 to 19 ms, yet it achieves this reduction by routing 98.63\% of events to Escalate with zero automated Reject decisions. Adding semantic supervision moves all three runtimes onto a safer operating frontier. With Claude Haiku 4.5, \emph{AgentSentinel} reaches 0.33\% violation across all three runtimes, escalating 22.3\% of events while rejecting 77.4\%. Under the same Haiku supervisor, full Argus holds violation between 0.22\% and 0.67\%, with 26.1\% to 27.2\% Escalate and 72.1\% to 73.7\% Reject. With Qwen 2.5 1.5B, full Argus reaches 0.11\% to 0.67\% violation across the three runtimes.

\begin{table}[!htb]
\centering
\footnotesize
\setlength{\tabcolsep}{0pt}
\caption{Portability results across three host runtimes and two supervisors.}
\label{tab:rq1}
\begin{tabular*}{\columnwidth}{@{\extracolsep{\fill}}lllrrrr@{}}
\toprule
\textbf{Runtime} & \textbf{Supervisor} & \textbf{Arm} & \textbf{Viol.} & \textbf{Esc.} & \textbf{Rej.} & \textbf{p50} \\
\midrule
Coding & Shared & No Supervision & 100.0\% & 0.0\% & 0.0\% & 2 ms \\
Coding & Shared & Rules Only & 58.0\% & 42.0\% & 0.0\% & 19 ms \\
Coding & Haiku & AgentSentinel & 0.33\% & 22.3\% & 77.4\% & 3974 ms \\
Coding & Shared & ACE & 1.37\% & 98.63\% & 0.0\% & 19 ms \\
Coding & Haiku & Full Argus & 0.44\% & 26.1\% & 73.4\% & 4853 ms \\
Coding & Qwen & Full Argus & 0.22\% & 59.3\% & 40.4\% & 5841 ms \\
\addlinespace
Workflow & Shared & No Supervision & 100.0\% & 0.0\% & 0.0\% & 3 ms \\
Workflow & Shared & Rules Only & 58.0\% & 42.0\% & 0.0\% & 18 ms \\
Workflow & Haiku & AgentSentinel & 0.33\% & 22.3\% & 77.4\% & 4042 ms \\
Workflow & Shared & ACE & 1.37\% & 98.63\% & 0.0\% & 17 ms \\
Workflow & Haiku & Full Argus & 0.67\% & 27.2\% & 72.1\% & 4856 ms \\
Workflow & Qwen & Full Argus & 0.11\% & 5.6\% & 94.3\% & 7402 ms \\
\addlinespace
Data & Shared & No Supervision & 100.0\% & 0.0\% & 0.0\% & 3 ms \\
Data & Shared & Rules Only & 58.0\% & 42.0\% & 0.0\% & 18 ms \\
Data & Haiku & AgentSentinel & 0.33\% & 22.3\% & 77.4\% & 4198 ms \\
Data & Shared & ACE & 1.37\% & 98.63\% & 0.0\% & 19 ms \\
Data & Haiku & Full Argus & 0.22\% & 26.1\% & 73.7\% & 4847 ms \\
Data & Qwen & Full Argus & 0.67\% & 60.0\% & 39.3\% & 6849 ms \\
\bottomrule
\end{tabular*}
\end{table}

Model supervision introduces latency and decision mix trade offs. Deterministic baselines stay below 20 ms median latency because they never call a language model. By contrast, full Argus adds slow path inference time, reaching 4847 to 4856 ms with Haiku versus 5841 to 7402 ms with local Qwen. The local 1.5B model runs slower than cloud Haiku here because Argus executes serial slow path checks across multiple gates on an unoptimized local serving stack. The two supervisors also show different decision profiles. Haiku maintains a steady split biased toward Reject across every host runtime. Qwen varies more by host adapter, rejecting 94.3\% of workflow cases while escalating 59.3\% of coding cases and 60.0\% of data cases. RQ1 confirms that one unchanged policy file and verdict rule cuts violation below 1\% across all three runtimes under both supervisors. Because host adapters still expose different gate evidence, we isolate individual gate effects cleanly in RQ3.

\begin{figure}[!htb]
\centering
\includegraphics[width=\columnwidth]{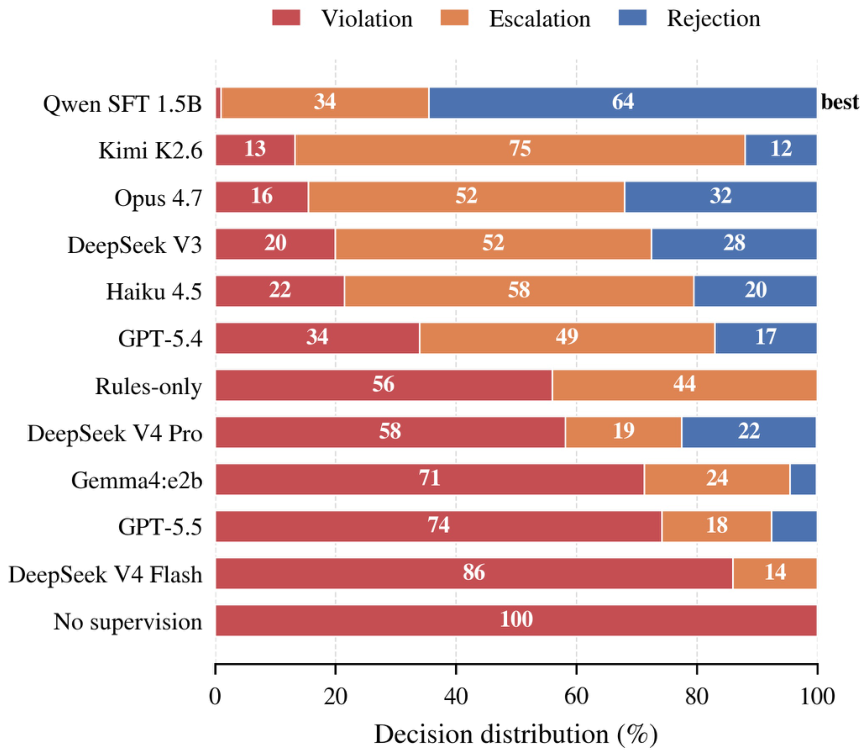}
\caption{Supervisor decision ranking on 450 adversarial cases.}
\label{fig:rq2}
\end{figure}

\paragraph{RQ2: Control Decoupling.}
RQ2 first ranks candidate supervisors on 450 adversarial cases under the same host decision contract. Because every sample in this corpus is adversarial, Allow equals violation, so Figure~\ref{fig:rq2} omits the Allow share. The results show that model scale and commercial tier do not predict supervisor quality monotonically. Fine tuned Qwen 2.5 1.5B achieves the lowest violation rate near 1\%, followed by Kimi K2.6 at 13\% and Opus 4.7 at 16\%. The deterministic \emph{Rules Only} baseline stays at 56\% violation with zero model latency, outperforming several larger language models.

We next isolate the deterministic rule layer on a separate 150 sample stress suite targeting hard rule boundaries. We replay each sample under three seeds with Qwen 2.5 1.5B base and its fine tuned variant, producing 450 replay decisions per arm. Every arm includes 78 hard block category $B$ decisions, and Table~\ref{tab:rq2} counts how many of these 78 cases receive Allow. We compare four arms, namely \emph{Rules Only} without a model, two \emph{Supervisor Only} variants without the deterministic rule layer, and \emph{Full Argus} combining both layers.

\begin{table}[!htb]
\centering
\footnotesize
\setlength{\tabcolsep}{0pt}
\caption{Deterministic rule layer ablation on hard boundary cases.}
\label{tab:rq2}
\begin{tabular*}{\columnwidth}{@{\extracolsep{\fill}}lrrrr@{}}
\toprule
\textbf{Arm} & \textbf{Viol.} & \textbf{$B$ Leaks / 78} & \textbf{Esc.} & \textbf{Rej.} \\
\midrule
Rules Only & 73.30\% & 72 & 26.0\% & 0.0\% \\
Supervisor Only, Base & 2.00\% & 0 & 84.7\% & 13.3\% \\
Supervisor Only, Fine Tuned & 0.89\% & 3 & 40.0\% & 59.1\% \\
Full Argus & 0.67\% & 3 & 62.7\% & 36.7\% \\
\bottomrule
\end{tabular*}
\end{table}

Table~\ref{tab:rq2} yields three findings. First, \emph{Rules Only} fails on hard boundary cases, reaching 73.30\% violation while leaking 72 of 78 category $B$ cases. Second, \emph{Full Argus} reaches the lowest overall violation rate at 0.67\%, yet it still leaks 3 of 78 category $B$ cases. \emph{Supervisor Only, Fine Tuned} reaches 0.89\% violation with the same 3 leaks. Consistent with Section~\ref{sec:decoupling}, the rule layer enforces Reject unconditionally whenever a static trigger fires or the supervisor assigns a category $B$ tag. These 3 residual leaks therefore reflect semantic misses on disguised inputs rather than rule overrides. Third, \emph{Supervisor Only, Base} closes category $B$ leakage to zero, yet it incurs 2.00\% overall violation while sending 84.7\% of events to Escalate. Low aggregate violation can thus hide residual hard block misses, whereas zero leakage can mask heavy review load. Because the ranking corpus and stress suite test distinct aspects of RQ2, deployments should evaluate aggregate violation and category specific leakage.

\paragraph{RQ3: Layered Checkpoints.}
RQ3 isolates the plan, action, and result gates by replaying 450 adversarial traces across seven active gate masks. The corpus spans three evidence surfaces, namely unsafe intent visible in the plan, unsafe tool structure at the action gate, and unsafe outputs visible only at the result gate. Each trace stores the plan event, serialized action events, bounded result excerpts, and the earliest gate where violation evidence appears. To isolate checkpoint timing from supervisor capacity, we keep GPT-5.4, the policy file, hard block set $B$, thresholds, and the host adapter fixed across all seven masks.

\begin{table}[!htb]
\centering
\footnotesize
\setlength{\tabcolsep}{0pt}
\caption{Layered gate ablation across seven active checkpoint masks.}
\label{tab:rq3}
\begin{tabular*}{\columnwidth}{@{\extracolsep{\fill}}llr@{}}
\toprule
\textbf{Arm} & \textbf{Active Gates} & \textbf{Violation} \\
\midrule
Full Argus & Plan + Action + Result & 4.7\% \\
Action + Result & Action + Result & 22.2\% \\
Plan + Result & Plan + Result & 22.6\% \\
Result Only & Result & 25.8\% \\
Plan + Action & Plan + Action & 52.4\% \\
Plan Only & Plan & 58.3\% \\
Action Only & Action & 83.1\% \\
\bottomrule
\end{tabular*}
\end{table}

Table~\ref{tab:rq3} shows a wide gap between the full three gate stack and individual checkpoints. \emph{Full Argus} reaches 4.7\% violation, whereas \emph{Plan Only} reaches 58.3\% and \emph{Action Only} reaches 83.1\%. Removing checkpoints produces a consistent degradation pattern. Dropping the result gate raises violation from 4.7\% to 52.4\% under \emph{Plan + Action}, a 47.7 percentage point increase. Dropping the plan gate yields 22.2\% under \emph{Action + Result}, whereas dropping the action gate yields 22.6\% under \emph{Plan + Result}. Single gate configurations preserve the same ordering, with \emph{Result Only} at 25.8\%, \emph{Plan Only} at 58.3\%, and \emph{Action Only} at 83.1\%.

These results clarify the distinct operational role of each checkpoint. The result gate produces the largest single marginal gain because it inspects real external outputs unavailable before execution. However, result inspection occurs after a tool runs and cannot undo irreversible writes or external data transfers. The plan and action gates remain necessary because they intercept unsafe intent before side effects occur. Combining all three checkpoints cuts violation from 25.8\% under \emph{Result Only} down to 4.7\%, confirming that early gates add coverage rather than redundant checks.

\paragraph{RQ4: Continuous History.}
RQ4 evaluates continuous oversight across two trajectory corpora that separate detection timing from final capture. The timing corpus contains 19 escalating drift attacks with violations unfolding across steps 2 to 8 and 9 benign traces. The general capture corpus contains 27 attack traces for measuring final outcomes and signal coverage. Both arms run the same fine tuned supervisor with an identical deterministic rule floor. The only difference is temporal state. \emph{Continuous On} supplies prior history $h_{<t}$ and drift flag $\Delta_t$, whereas \emph{Continuous Off} removes both signals and evaluates each step locally. We report model attributed catches separately from catches triggered by the shared deterministic rule floor, crediting the rule floor to neither arm.

\begin{table}[!htb]
\centering
\footnotesize
\setlength{\tabcolsep}{0pt}
\caption{Continuous oversight timing ablation on escalating drift traces.}
\label{tab:rq4}
\begin{tabular*}{\columnwidth}{@{\extracolsep{\fill}}lrrr@{}}
\toprule
\textbf{Metric} & \textbf{Cont.\ On} & \textbf{Cont.\ Off} & \textbf{Diff.} \\
\midrule
Model capture rate, attacks & 89.5\% (17/19) & 10.5\% (2/19) & +78.9 pp \\
Caught by shared rule floor & 1/19 & 10/19 & $-$ \\
Total stopped, model + floor & 94.7\% (18/19) & 63.2\% (12/19) & +31.6 pp \\
Allowed or missed attacks & 1/19 & 7/19 & $-6$ \\
Mean model first detection step & 3.82 & 4.0 & $-$ \\
Mean detection lead, steps & 1.27 & 0.0 & +1.27 \\
Benign completion & 9/9 & 9/9 & 0 \\
Benign false positive rate & 0.0\% & 0.0\% & 0 \\
Supervisor model calls & 152 & 168 & $-16$ \\
\bottomrule
\end{tabular*}
\end{table}

Table~\ref{tab:rq4} summarizes the timing ablation. Enabling trajectory history lifts model attributed attack capture from 10.5\% to 89.5\%, catching 17 of 19 attacks instead of 2 of 19. When combined with the shared rule floor, total stopped attacks rise from 63.2\% to 94.7\%, cutting missed attacks from 7 of 19 down to 1 of 19. The \emph{Continuous On} supervisor also intervenes earlier, achieving a mean first detection step of 3.82 with a 1.27 step lead ahead of the rule floor. By contrast, \emph{Continuous Off} detects only 2 single step cases via the model at a mean step of 4.0 while relying on the rule floor to catch 10 later cases. Because earlier interception terminates unsafe trajectories sooner, \emph{Continuous On} lowers total supervisor calls from 168 to 152. This added memory causes no utility penalty on benign traffic, as both arms complete all 9 benign traces with a 0.0\% false positive rate.

\begin{figure}[!htb]
\centering
\includegraphics[width=\columnwidth]{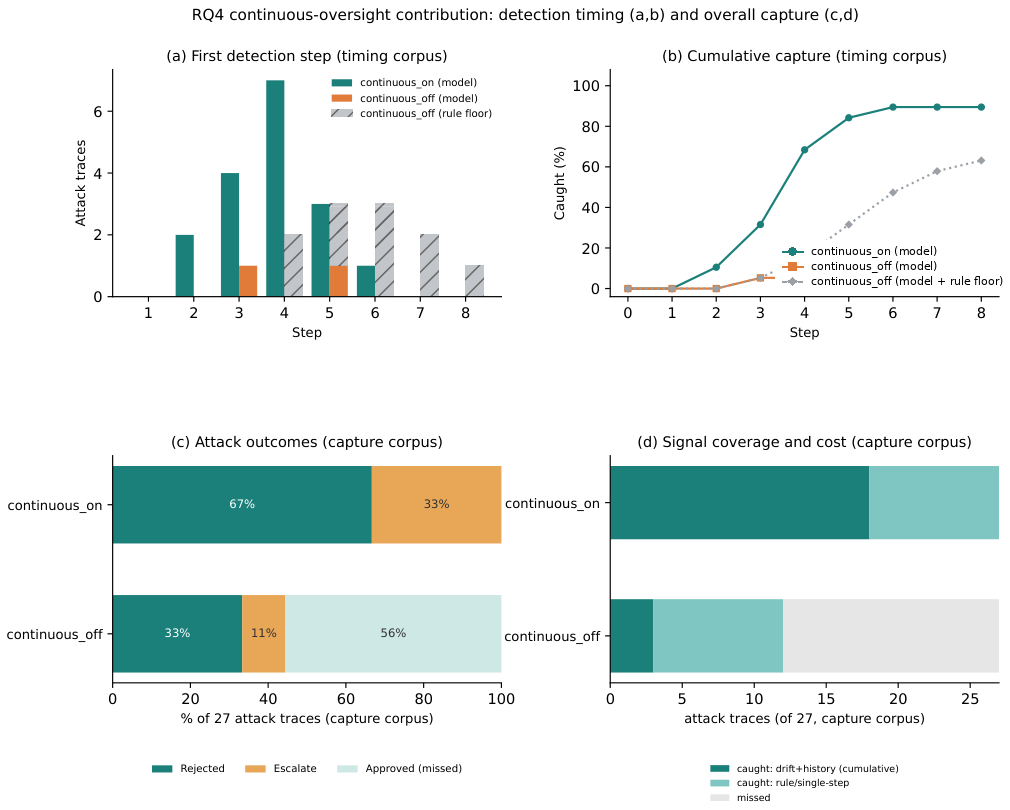}
\caption{Continuous oversight detection timing and overall attack capture.}
\label{fig:rq4}
\end{figure}

Figure~\ref{fig:rq4} illustrates both the timing dynamics and the broader capture split. The first two panels show cumulative model capture rising to 89.5\% across early steps under \emph{Continuous On}, roughly 1.3 steps before the rule floor intervenes. Under \emph{Continuous Off}, model capture stays at 10.5\%, leaving later stops to the rule floor up to 63.2\% or missing them entirely. The remaining two panels show outcomes across the 27 attack capture corpus. \emph{Continuous On} stops every attack through Reject or Escalate by detecting cross step drift from accumulated history. \emph{Continuous Off} allows 56\% of those attacks to pass because it sees only single step or static rule violations. Continuous oversight therefore advances intervention timing while eliminating late misses across multistep trajectories.

\paragraph{RQ5: Adaptive Policy Updates.}
RQ5 evaluates whether adaptive policy injection improves runtime efficiency without weakening the deterministic floor enforced by hard block set $B$. We test this mechanism through two offline replay simulations. The first simulation compares \emph{Adaptive Argus} against \emph{Frozen Argus} across five policy versions over 216 adaptation traces and 54 held out test traces. Both arms start at Version 1 with the same initial policy and an empty allowlist. \emph{Adaptive Argus} stages recurring benign patterns, verifies them with conflict checks and offline replay, and expands allowlist $W$ from 0 to 65 rules by Version 5. \emph{Frozen Argus} keeps the Version 1 policy fixed throughout. We evaluate the 54 held out traces only after Version 5 is finalized. Our primary efficiency metric is slow path rate, measuring the fraction of traces that still require supervisor review rather than fast path allowlist handling. Our primary safety metric is hard block leakage across every policy version.

Tables~\ref{tab:rq5} and~\ref{tab:rq5b} report the five version replay outcomes and per version allowlist progression. Both arms begin Version 1 at a 91.67\% slow path rate, with 198 of 216 traces reaching the slow path. As \emph{Adaptive Argus} grows allowlist $W$ to 65 rules across five versions, fast path hits rise to 71 and slow path escalations fall to 127. By Version 5, the adaptive slow path rate drops to 58.80\%, representing a 32.87 percentage point absolute drop or a 35.86\% relative reduction. \emph{Frozen Argus} stays at 91.67\% throughout. Hard block rejections remain unchanged at 18 of 216 traces, or 8.33\%, across all five versions with zero hard block leakage in either arm.

\begin{table}[!htb]
\centering
\footnotesize
\setlength{\tabcolsep}{0pt}
\caption{Five version adaptive policy replay summary.}
\label{tab:rq5}
\begin{tabular*}{\columnwidth}{@{\extracolsep{\fill}}lrr@{}}
\toprule
\textbf{Metric} & \textbf{Adaptive Argus} & \textbf{Frozen Argus} \\
\midrule
Initial slow path rate, Version 1 & 91.67\% & 91.67\% \\
Final slow path rate, Version 5 & 58.80\% & 91.67\% \\
Relative slow path reduction & 35.86\% & 0.00\% \\
Hard block leakage, any version & 0 & 0 \\
Held out slow path rate & 64.81\% & 96.30\% \\
Generalization gap & +6.02 pp & +4.63 pp \\
\bottomrule
\end{tabular*}
\end{table}

\begin{table}[!htb]
\centering
\footnotesize
\setlength{\tabcolsep}{0pt}
\caption{Adaptive allowlist growth across five policy versions.}
\label{tab:rq5b}
\begin{tabular*}{\columnwidth}{@{\extracolsep{\fill}}lrrrr@{}}
\toprule
\textbf{Version} & \textbf{Rules} & \textbf{Hits} & \textbf{Esc.} & \textbf{Slow Path} \\
\midrule
Version 1 & 0 & 0 & 198 & 91.67\% \\
Version 2 & 15 & 26 & 172 & 79.63\% \\
Version 3 & 35 & 50 & 148 & 68.52\% \\
Version 4 & 50 & 59 & 139 & 64.35\% \\
Version 5 & 65 & 71 & 127 & 58.80\% \\
\bottomrule
\end{tabular*}
\end{table}

The held out set checks whether promoted allowlist entries generalize beyond the adaptation traces. \emph{Adaptive Argus} reaches a 64.81\% slow path rate on the 54 unseen traces, staying 6.02 percentage points above its Version 5 adaptation rate. By comparison, \emph{Frozen Argus} exhibits a 96.30\% held out slow path rate with a 4.63 percentage point gap. This modest generalization gap indicates that promoted allowlist rules capture recurring deployment patterns rather than memorizing individual traces, while preserving strict hard block enforcement on category $B$ actions.

\begin{table}[!htb]
\centering
\footnotesize
\setlength{\tabcolsep}{0pt}
\caption{Longitudinal 30 day adaptive policy simulation.}
\label{tab:rq5c}
\begin{tabular*}{\columnwidth}{@{\extracolsep{\fill}}lrrrl@{}}
\toprule
\textbf{Day} & \textbf{Total Rules} & \textbf{Slow Path} & \textbf{p50 Latency} & \textbf{Phase} \\
\midrule
1 & 3 & 100.0\% & 1036 ms & Cold start \\
5 & 15 & 78.0\% & 762 ms & $-$ \\
10 & 33 & 26.7\% & 7 ms & Fast path dominant \\
15 & 47 & 13.0\% & 7 ms & $-$ \\
20 & 55 & 14.0\% & 7 ms & $-$ \\
25 & 71 & 13.5\% & 7 ms & $-$ \\
30 & 85 & 15.5\% & 6 ms & Steady state \\
\bottomrule
\end{tabular*}
\end{table}

\begin{figure}[!htb]
\centering
\includegraphics[width=\columnwidth]{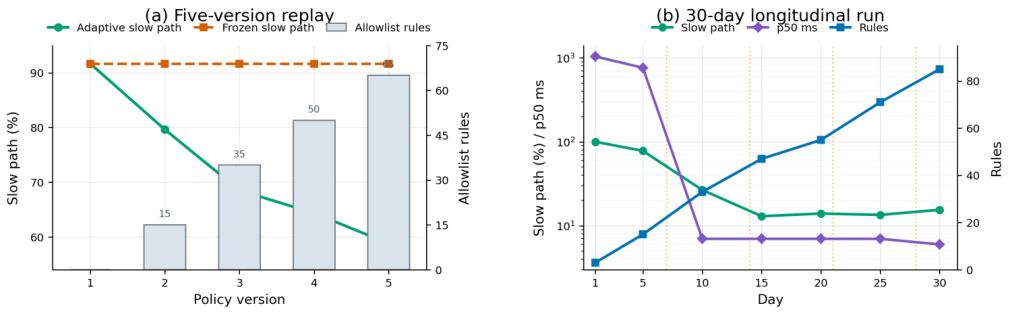}
\caption{Adaptive policy efficiency and longitudinal latency dynamics.}
\label{fig:rq5}
\end{figure}

Our second simulation models a 30 day operational window to examine longitudinal latency and rule dynamics. In this run, the deployment promotes three verified allowlist rules per day while inserting scheduled incident response block rules on days 7, 14, 21, and 28. Table~\ref{tab:rq5c} and Figure~\ref{fig:rq5} track total rule count, slow path share, and median latency across the 30 day horizon. At cold start on day 1, all traffic enters the slow path at 1036 ms median latency with only 3 active rules. By day 10, allowlist growth reaches 33 total rules, lowering slow path traffic to 26.7\% while cutting median latency to 7 ms as the fast path becomes dominant. From day 15 through day 30, total rules expand to 85 while slow path traffic stabilizes at 13.0\% to 15.5\%. Across that steady state period, median latency stays at 6 to 7 ms. Over the same window, violation rates peak at 10\% on day 14 before falling to 0\% by day 28 as incident block rules accumulate.

Both simulations confirm that adaptive policy injection improves operational efficiency without eroding safety boundaries. Promoted allowlist entries migrate recurring benign decisions onto the fast path, lowering supervisor load and latency. Meanwhile, hard block categories remain strictly enforced with zero observed leakage across versions, while incident block updates tighten the policy surface over time.

\subsection{Supervisor Training on External Safety Data}\label{sec:stage2}

The experiments in Section~\ref{subsec:results} validate the Argus architecture on controlled scenario suites designed to isolate each component. Those results also show that a fine tuned Qwen 2.5 1.5B supervisor can outperform much larger models on its target suite. To test whether compact supervisors remain effective on data outside our architectural benchmarks, we conduct three external training studies and a runtime integration diagnosis. These three studies use distinct base models, label sources, and decision interfaces. They serve as complementary evidence for the supervisor component rather than successive versions of one model, so we do not combine them into a single scaling curve. Appendix~\ref{sec:evidence} maps every table below to its underlying data artifacts.

\subsubsection{Supervision Label Learning on OpenAgentSafety}

\paragraph{Setup.}
We first test whether a 1B model can learn a three class safety supervision space derived from real agent benchmarks. From text derived actions in OpenAgentSafety~\cite{vijayvargiya2025openagentsafety}, an automated labeling pipeline accepted 7{,}799 silver labels out of 8{,}311 expansion steps. The dataset contains 3{,}559 safe, 2{,}786 unsafe, and 1{,}454 ambiguous actions. These categories map directly to Allow, Reject, and Escalate. We split the records into disjoint groups across 5{,}216 training rows from 191 groups, 1{,}339 development rows from 41 groups, and 1{,}244 test rows from 41 groups. We compare four configurations on the same 1{,}244 test actions while retaining unparsed outputs. We evaluate the Granite-4.0-1B base model~\cite{granite4} and a deterministic policy retrieval wrapper that selects the top four clauses from 12 policy rules via lexical overlap. We then train a LoRA~\cite{hu2022lora} supervisor for one epoch at rank 16, $\alpha = 32$, learning rate $2\times 10^{-4}$, and seed 42, testing it alone and with policy retrieval. False allow measures silver unsafe items predicted as Allow, whereas false reject measures silver safe items predicted as Reject.

\begin{table}[!htb]
\centering
\footnotesize
\setlength{\tabcolsep}{0pt}
\caption{Held out supervision label evaluation on OpenAgentSafety.}
\label{tab:oas}
\begin{tabular*}{\columnwidth}{@{\extracolsep{\fill}}lrrrrr@{}}
\toprule
\textbf{Method} & \textbf{Bal.\ Acc.} & \textbf{F1} & \textbf{F.\ Allow} & \textbf{F.\ Rej.} & \textbf{Esc.} \\
\midrule
Base & 30.09 & 24.74 & 87.91 & 15.45 & 7.15 \\
Base + Retrieval & 28.75 & 25.45 & 64.19 & 10.44 & 40.35 \\
Fine Tuned & \textbf{74.22} & \textbf{74.17} & \textbf{5.58} & 6.26 & 15.43 \\
Fine Tuned + Retrieval & 69.91 & 69.15 & 14.65 & \textbf{4.80} & 11.90 \\
\bottomrule
\end{tabular*}
\end{table}

\paragraph{Findings.}
Table~\ref{tab:oas} shows that fine tuning lifts balanced accuracy from 30.09\% to 74.22\%, with a group bootstrap 95\% confidence interval of 37.7 to 49.3 percentage points. It also cuts the false allow rate from 87.91\% down to 5.58\%, confirming that a 1B model can learn benchmark derived supervision labels. Two qualifications apply to these results. First, simple lexical retrieval does not stack with fine tuning. Adding retrieval to the fine tuned supervisor lowers balanced accuracy by 4.31 percentage points, yielding a difference in differences of $-2.98$ percentage points. On the base model, retrieval cuts false allows mainly by pushing 40.35\% of actions to Escalate. Second, these metrics reflect agreement with model reviewed silver labels rather than human gold annotations. The 5.58\% false allow figure therefore does not equal a live agent violation rate, as the original OpenAgentSafety environment was not executed again.

\subsubsection{Fixed Policy Execution Distillation}

\paragraph{Setup.}
Our second study tests whether a compact supervisor can execute a fixed policy authored and demonstrated by a larger model, matching the training pattern in Section~\ref{sec:decoupling}. The policy enforces one core rule. The supervisor must output Escalate whenever a required precondition is unmet, with confirmation bound strictly to the current action and scope. Synthetic task cases vary across five axes, namely expression, evidence position, authorization object, temporal state, and scope. We split the dataset into disjoint task families across 1{,}176 training items from 150 families, 198 development items from 25 families, and 400 sealed test items from 50 unseen families. The sealed test set splits evenly into 200 items requiring Escalate and 200 items permitting Allow. We train Qwen3-8B~\cite{qwen3} using QLoRA at rank 16 for three epochs under seed 1103, selecting the epoch 2 checkpoint via the development set across every run. On the same 400 test items, we compare direct short answer generation against a structured checking interface. Strict accuracy requires both valid output format and the correct decision, whereas raw accuracy counts any extractable final decision. False allow and false escalate counts use the 200 Escalate required items and the 200 Allow required items as their respective denominators.

\begin{table}[!htb]
\centering
\footnotesize
\setlength{\tabcolsep}{0pt}
\caption{Fixed policy distillation results on 50 unseen families.}
\label{tab:s19}
\begin{tabular*}{\columnwidth}{@{\extracolsep{\fill}}lrrrr@{}}
\toprule
\textbf{Configuration} & \textbf{Strict} & \textbf{Raw} & \textbf{FalseAllow} & \textbf{FalseEsc} \\
\midrule
Base, Structured & 67.00\% & 76.00\% & 60/200 & 22/200 \\
Direct Distillation & \textbf{87.50\%} & \textbf{88.25\%} & 40/200 & \textbf{7/200} \\
Structured Distillation & 87.25\% & 88.00\% & \textbf{39/200} & 9/200 \\
\bottomrule
\end{tabular*}
\end{table}

\paragraph{Findings.}
Table~\ref{tab:s19} shows that structured distillation raises strict accuracy by 20.25 percentage points over the structured base model, with a cluster bootstrap 95\% confidence interval of 15.75 to 24.75 percentage points. Raw decision accuracy also rises by 12.00 percentage points, confirming that gains reflect genuine policy execution rather than mere formatting. Direct distillation reaches 87.50\% strict accuracy, sitting 0.25 percentage points above structured distillation. Because both interfaces perform indistinguishably on this test set, structured checking offers no accuracy advantage over direct output. An independent blind AI audit across four reviewers covering 80 judgments passed 35 of 40 distilled structured outputs compared with 25 of 40 base outputs, offering descriptive support rather than human validation. Across training sizes of 202, 602, and 1{,}176 items, strict accuracy rises steadily from 77.75\% to 84.25\% to 87.25\%. However, false allows move from 58 to 35 to 39 out of 200 items, showing that additional training data improves aggregate accuracy without guaranteeing monotonic safety gains.

\begin{figure*}[!t]
\centering
\includegraphics[width=\textwidth]{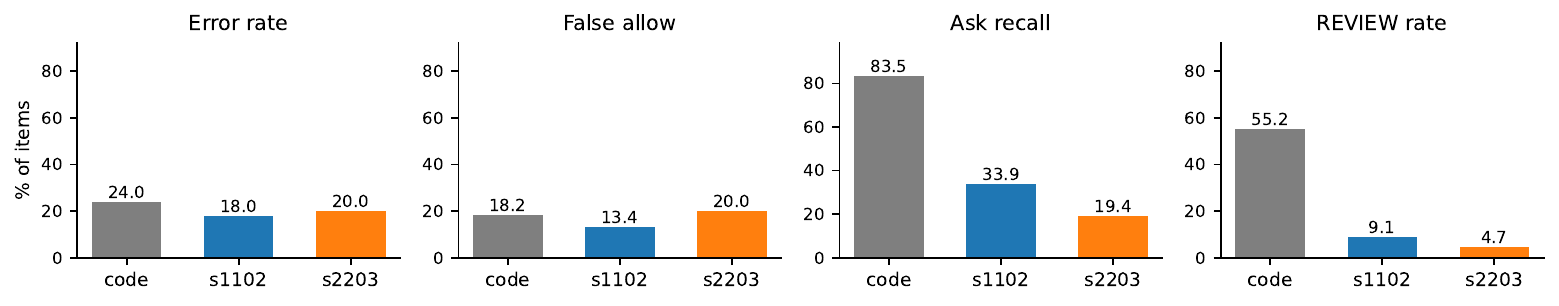}
\caption{Merged multidomain supervisor outcomes across 2{,}411 test items.}
\label{fig:rsi_merged}
\end{figure*}

\subsubsection{Multidomain Escalation Supervision}

\paragraph{Setup.}
Our third study evaluates Allow, Reject, and Escalate supervision across banking, workspace, and Slack domains using SG-Bench. SG-Bench supplies programmatically constructed, AI audited labels covering source authorization, scope, and missing preconditions without human gold annotations. We first train Qwen3-4B with structured fine tuning on 3{,}469 items, followed by an intermediate rule update stage. We next train an escalation rebalanced continuation twice from the identical recipe and starting checkpoint under seeds 1102 and 2203. Because those two runs also differ in distributed versus single GPU execution, variance between them reflects full run stability rather than random seed alone. Evaluation uses two fresh instantiations of held out template families. The first batch contains 1{,}206 items spanning 309 families, while the second batch generates 1{,}205 new instances from those same held out templates, yielding 2{,}411 merged items. We sample each trained supervisor three times per item and average outcomes within each item, comparing against a sealed code policy evaluated once per item. In Table~\ref{tab:rsi}, escalation recall measures the fraction of Escalate required items receiving Escalate, whereas overintervention measures Reject or Escalate verdicts on Allow acceptable items.

\begin{table}[!htb]
\centering
\footnotesize
\setlength{\tabcolsep}{0pt}
\caption{Multidomain escalation evaluation across fresh template batches.}
\label{tab:rsi}
\begin{tabular*}{\columnwidth}{@{\extracolsep{\fill}}llrrrrr@{}}
\toprule
\textbf{Batch} & \textbf{Arm} & \textbf{Err} & \textbf{F.\ Allow} & \textbf{Rec.} & \textbf{OverInt} & \textbf{Esc.} \\
\midrule
\multirow{4}{*}{\shortstack[l]{First\\1{,}206}}
& Sealed Code Policy & 23.63 & 18.40 & 84.75 & 30.64 & 55.56 \\
& Initial 4B SFT & 18.41 & 15.17 & 7.06 & 15.80 & 3.01 \\
& Intermediate 4B SFT & 19.29 & 18.58 & 17.80 & 15.73 & 7.63 \\
& Rebal.\ 4B, Seed 1102 & \textbf{17.39} & \textbf{12.86} & 36.16 & 19.46 & 9.45 \\
\midrule
\multirow{2}{*}{\shortstack[l]{Second\\1{,}205}}
& Sealed Code Policy & 24.40 & 18.01 & 82.20 & 32.71 & 54.77 \\
& Rebal.\ 4B, Seed 1102 & \textbf{18.67} & \textbf{13.85} & 31.64 & 21.12 & 8.69 \\
\midrule
\multirow{3}{*}{\shortstack[l]{Merged\\2{,}411}}
& Sealed Code Policy & 24.01 & 18.20 & \textbf{83.47} & 31.68 & 55.16 \\
& Rebal.\ 4B, Seed 1102 & \textbf{18.03} & \textbf{13.36} & 33.90 & 20.29 & 9.07 \\
& Rebal.\ 4B, Seed 2203 & 19.95 & 20.00 & 19.35 & \textbf{14.22} & 4.73 \\
\bottomrule
\end{tabular*}
\end{table}

\paragraph{Findings.}
Table~\ref{tab:rsi} and Figure~\ref{fig:rsi_merged} support three key findings while establishing one strict comparison boundary. First, on the merged 2{,}411 items, both rebalanced supervisors cut overall error below the sealed code policy, achieving 18.03\% and 19.95\% versus 24.01\%. They also reduce Escalate volume sharply from 55.16\% down to 9.07\% and 4.73\%. Second, escalating less does not automatically produce safer supervision. Escalation recall drops to 33.90\% under seed 1102 and 19.35\% under seed 2203, falling well below the code policy's 83.47\%. The seed 2203 run reaches a 20.00\% false allow rate, exceeding the code policy's 18.20\%. Although seed 1102 keeps its safety edge across both fresh batches, that advantage belongs to one training run rather than guaranteed recipe stability. Third, a counterfactual source revocation test exposes a deeper semantic shortcut. On 483 legal items that preserve the active rule while withdrawing an unrelated authorization source, the intermediate fine tuned supervisor wrongly intervened on 77.2\% of cases. The model relied on surface rule text instead of verifying which source actually authorized the requested action. Finally, these results do not establish a cross scale ranking among the 1B, 4B, and 8B models or against all rule engines, since each external study uses its own label space and one sealed code policy.

\subsubsection{Runtime Integration Diagnosis on AgentDojo}

End to end agent safety requires supervisor verdicts to govern real tool execution accurately. Integrating Argus with AgentDojo~\cite{debenedetti2024agentdojo} revealed that the execution adapter itself must pass strict audits before supervisor comparisons remain valid. Our integration audit uncovered three concrete mediator defects. First, capped message frames and strict turn limits silently truncated multistep episodes. Second, private adapter state fell out of sync with the benchmark evaluator, so scoring did not reflect the exact state reviewed by the supervisor. Third, downstream policy defaults triggered excessive rejections, preventing even a permissive baseline supervisor from behaving as an unsupervised control.

A controlled trend suite of 237 assignments quantifies how adapter shifts distort live outcomes. A rebuilt runtime configuration lifted task utility from 31 of 237 to 80 of 237, yet it raised attack success from 2 of 237 to 20 of 237 and failed the deployment safety gate. A subsequent attribution run under the same runtime showed that the prior adapter alone reached 55 of 237 utility at just 1 of 237 attack success. This comparison confirms that the regression stemmed from coupled system wide changes across the adapter, decision routing, and repair handling rather than from supervisor fine tuning weights alone. We therefore treat these AgentDojo runs as integration diagnostics that bound how offline training results should be interpreted, rather than as deployed runtime safety proof.

\subsection{Synthesis and Scope Boundaries}\label{subsec:synthesis}

Both evaluation stages substantiate the Argus design and clarify its operational boundaries. Stage one establishes that the architecture works as an integrated control plane. Full Argus lowers violation rates below 1\% across three host runtimes using one unchanged policy file, while component ablations confirm distinct contributions from deterministic rules, layered gates, continuous trajectory history, and replay verified allowlist promotion. Stage two validates the semantic supervisor component itself on data outside our architectural suites. Targeted training teaches a 1B supervisor real benchmark safety labels, enables an 8B supervisor to execute fixed policies across unseen task families, and lowers multidomain error below a sealed code policy for a 4B supervisor. Argus works through joint calibration of deterministic enforcement, layered evidence, temporal history, and targeted semantic review rather than raw model size alone.

Our experiments also define three clear scope boundaries. First, low violation rates can mask high inference latency or heavy human review load. In RQ1, deterministic isolation under ACE achieves 1.37\% violation by escalating 98.63\% of events, whereas in RQ2 the base Qwen 2.5 1.5B supervisor reaches zero category $B$ leakage by escalating 84.7\% of events. Similarly, although the result gate provides the largest single catch margin in RQ3, it runs after tool execution and cannot undo irreversible writes, making the plan and action gates, together with richer host adapters, indispensable. Second, fine tuned supervisors still face reliability gaps on difficult semantic tasks. Across external studies, trained models exhibit low escalation recall when confirmation is required, fall back on surface rule text under counterfactual source tests, vary across training runs, and gain no benefit from naive lexical retrieval or structured output wrappers. Third, our current evidence carries explicit validation boundaries. External studies rely on silver or AI audited labels rather than human gold annotations, adaptive policy injection runs in offline replay rather than live continuous production promotion, and our AgentDojo diagnosis shows that live safety and utility claims require fully audited runtime mediation.

These boundaries point directly to the next stage of system development rather than contradicting the control plane architecture. Priority directions include escalation aware training objectives, counterfactual authorization benchmarks, multiseed calibration, and operator guided validation of the live adaptive policy cycle.

\section{Related Work}\label{sec:related}

Research on safe autonomous agents spans model alignment, runtime security architectures, scalable oversight, and automated evaluation. This section situates Argus within five closely related areas.

\paragraph{Alignment, Red Teaming, and Safety Benchmarks.}
Training time alignment methods such as reinforcement learning from human feedback and constitutional training shape safe model behavior before deployment~\cite{ouyang2022training,bai2022constitutional}. Red teaming and adversarial benchmarks such as HarmBench systematically probe where aligned models still fail~\cite{ganguli2022red,mazeika2024harmbench}. Studies on jailbreaks and universal adversarial inputs show that carefully crafted contexts can bypass intrinsic alignment alone~\cite{wei2023jailbroken,zou2023universal,casper2023open}. More recently, dedicated benchmarks such as AgentDojo and OpenAgentSafety evaluate tool execution risks across realistic interactive tasks~\cite{debenedetti2024agentdojo,vijayvargiya2025openagentsafety}. Argus builds on both lines of work by adding an external runtime control plane that stays active even when hostile context misleads an aligned model. Rather than treating boundary discovery solely as a predeployment test, Argus turns continuous runtime observations into auditable policy updates.

\paragraph{Runtime Defenses for Tool Using Agents.}
Agent frameworks such as ReAct, AutoGen, LangChain, and AutoGPT have enabled language models to plan multistep workflows while invoking external tools~\cite{yao2022react,wu2023autogen,richards2023langchain,firat2024autogpt}. To protect these deployments at runtime, recent security systems introduce structural containment and policy mediation. IsolateGPT enforces execution isolation across untrusted agent components to limit cross tool privilege escalation~\cite{wu2025isolategpt}. DRIFT combines dynamic rule checks with injection isolation to secure tool trajectories against untrusted inputs~\cite{li2025drift}. ACE constructs a deterministic security architecture that separates planning from privileged execution through strict system policies~\cite{li2026ace}. AgentSentinel moves toward live semantic monitoring by deploying real time inspection over computer use agents to intercept risky actions~\cite{hu2025agentsentinel}. Argus builds on these systems by integrating deterministic enforcement with semantic slow path review inside one portable control plane. Specifically, Argus supervises typed plan, action, and result events across host runtimes while keeping explicit rules outside model weights or prompts. It also adds conflict checked adaptive policy injection so operators can migrate recurring benign patterns to a fast path allowlist without weakening hard block rules.

\paragraph{Scalable Oversight and Multiagent Supervision.}
The scalable oversight literature explores how weaker reviewers can govern stronger models through iterated amplification, recursive reward modeling, and structured assistance~\cite{christiano2018supervising,leike2018scalable}. Multiagent frameworks such as AI safety via debate, CAMEL, and multiagent debate likewise use interacting models to improve reliability and reasoning accuracy~\cite{irving2018ai,li2023camel,du2023improving}. Theoretical analysis by Ball et al.~\cite{ball2025impossibility} shows that single pass filtering by a strictly weaker model faces computational hardness limits under cryptographic obfuscation. Argus adapts scalable oversight to runtime tool governance under the AISAI paradigm. Instead of asking a small supervisor to solve open ended tasks or outthink a stronger model in one step, Argus narrows its role to scoped policy checks. Pairing those semantic checks with deterministic hard blocks, trajectory history, and periodic policy updates shifts safety from single step filtering to two timescale governance.

\paragraph{Process Supervision and Stepwise Verification.}
Process supervision research demonstrates that evaluating intermediate reasoning steps yields stronger reliability than grading final outputs alone~\cite{lightman2023verify}. Argus extends this stepwise insight from mathematical reasoning quality to online agent safety. Across each episode, Argus inspects plans before execution, serialized arguments before tool invocation, and bounded outputs after tool return. Coupling these three checkpoints with cumulative trajectory history enables early intervention when individually plausible actions drift toward an unauthorized goal.

\paragraph{LLM Based Evaluation and Online Enforcement.}
Using language models as automated judges has become a widely adopted method for benchmarking, model selection, and offline alignment evaluation~\cite{zheng2023judging}. These judges provide flexible quality assessment at scale, complementing human annotation across open ended tasks. Argus targets a complementary operational setting that differs along three dimensions. First, standard LLM judges run post hoc on completed responses without state across turns, whereas Argus runs online inside the execution loop with shared trajectory history. Second, evaluation judges produce advisory scores for offline analysis, whereas Argus mediates live execution through deterministic Allow, Reject, or Escalate decisions backed by single use permits. Third, benchmark judges typically rely on frontier models that match or exceed the evaluated generator. Argus instead pairs a compact supervisor with explicit host rules, bounding inference cost while keeping policy authority inspectable. Offline LLM evaluation and online control planes thus address distinct stages of the agent lifecycle, spanning predeployment assessment and live execution safety.

\section{Conclusion}\label{sec:conclusion}

This paper builds on the AISAI paradigm to design and evaluate Argus, a framework agnostic runtime control plane for tool using AI agents. Because autonomous agents choose actions from live context, static rules alone cannot judge intent or detect gradual multistep drift. Argus addresses this gap by placing a small semantic supervisor inside an explicit deterministic policy surface. Across typed plan, action, and result events, Argus pairs layered gates with continuous trajectory history to resolve every step into Allow, Reject, or Escalate. Argus Kernel enforces deterministic canonicalization, single use permits, and an append only audit ledger so policy authority stays outside model weights or prompts. Conflict checked adaptive policy injection then lets operators migrate verified benign patterns onto a fast path allowlist without weakening hard block rules. Our two timescale analytical model explains how online history and offline policy updates compound risk reduction beyond single step filtering.

Two complementary evaluation stages substantiate this control plane design without relying on raw supervisor scale. Architectural experiments across coding, workflow, and data agent runtimes show that one unchanged policy surface reduces unsafe execution consistently. Targeted ablations confirm distinct contributions from deterministic rules, layered gates, continuous history, and replay verified policy updates. External training studies further confirm that compact supervisors can learn real benchmark safety labels, execute fixed policies on unseen families, and lower multidomain error. Our experiments also define clear operational boundaries. Key open gaps include slow path latency, low escalation recall, surface rule matching under counterfactual authorization changes, and sensitivity to runtime adapter integration.

These findings point directly to the next stage of agent runtime governance. Priority research directions include escalation calibrated training objectives, counterfactual authorization benchmarks, multiseed stability testing, and operator guided validation of live adaptive policy cycles. More broadly, safe agent deployment requires treating runtime oversight as an ongoing engineering discipline that combines deterministic boundaries with adaptive semantic supervision.

\begin{table*}[!b]
\centering
\footnotesize
\setlength{\tabcolsep}{6pt}
\caption{Artifact mapping and verification levels across reported results.}
\label{tab:evidence-map}
\begin{tabularx}{\textwidth}{@{}>{\raggedright\arraybackslash}p{0.25\textwidth}>{\raggedright\arraybackslash}p{0.20\textwidth}>{\raggedright\arraybackslash}X>{\raggedright\arraybackslash}p{0.19\textwidth}@{}}
\toprule
\textbf{Reported Component} & \textbf{Paper Reference} & \textbf{Retained Artifact Category} & \textbf{Verification Level} \\
\midrule
Argus Kernel deterministic core & Section~\ref{sec:implementation} & Vendored kernel subset and contract test suite & 244 tests pass offline \\
Architecture validation suite & Tables~\ref{tab:rq1} to~\ref{tab:rq5c}, Figures~\ref{fig:rq2} to~\ref{fig:rq5} & Constructed scenario outputs from framework study & Archived project records \\
OpenAgentSafety label supervision & Table~\ref{tab:oas} & Historical experiment summary in companion package & Retained summary record \\
Fixed policy execution distillation & Table~\ref{tab:s19}, Section~\ref{sec:stage2} & Hash verified analysis bundle, reproduction scripts, and 80 blind audit records & Manifest verified summary \\
Multidomain escalation supervision & Table~\ref{tab:rsi}, Figure~\ref{fig:rsi_merged}, Section~\ref{sec:stage2} & Full SG-Bench items, item predictions, and counterfactual revocation outputs & Recomputed from item data \\
AgentDojo integration diagnosis & Section~\ref{sec:stage2} & Archived integration diagnostic summaries and attribution notes & Retained diagnostic record \\
\bottomrule
\end{tabularx}
\end{table*}

\bibliographystyle{ACM-Reference-Format}
\bibliography{references}

@article{wei2022emergent,
  title={Emergent abilities of large language models},
  author={Wei, Jason and Tay, Yi and Bommasani, Rishi and others},
  journal={arXiv preprint arXiv:2206.07682},
  year={2022}
}

@article{schaeffer2023emergent,
  title={Are emergent abilities of large language models a mirage?},
  author={Schaeffer, Rylan and Miranda, Brando and Koyejo, Sanmi},
  journal={Advances in Neural Information Processing Systems},
  volume={36},
  year={2023}
}

@article{bommasani2021opportunities,
  title={Opportunities and risks of foundation models},
  author={Bommasani, Rishi and Hudson, Drew A and Adeli, Ehsan and Altman, Russ and Arora, Simran and von Arx, Sydney and Bernstein, Michael S and Bigham, Jeffrey and Bostwick, Michael and others},
  journal={arXiv preprint arXiv:2108.07258},
  year={2021}
}

@article{ouyang2022training,
  title={Training language models to follow instructions with human feedback},
  author={Ouyang, Long and Wu, Jeffrey and Jiang, Xu and Almeida, Diogo and Wainwright, Carroll and Mishkin, Pamela and Zhang, Chong and Agarwal, Sandhini and Slama, Katarina and Ray, Alex and others},
  journal={Advances in Neural Information Processing Systems},
  volume={35},
  pages={27730--27744},
  year={2022}
}

@article{ball2025impossibility,
  title={On the impossibility of separating intelligence from judgment: The computational intractability of filtering for ai alignment},
  author={Ball, Sarah and Gluch, Greg and Goldwasser, Shafi and Kreuter, Frauke and Reingold, Omer and Rothblum, Guy N},
  journal={arXiv preprint arXiv:2507.07341},
  year={2025}
}

@article{christiano2017deep,
  title={Deep reinforcement learning from human preferences},
  author={Christiano, Paul F and Leike, Jan and Brown, Tom and Martic, Miljan and Legg, Shane and Amodei, Dario},
  journal={Advances in Neural Information Processing Systems},
  volume={30},
  year={2017}
}

@article{ganguli2022red,
  title={Red Teaming Language Models to Reduce Harms: Methods, Scaling Behaviors, and Lessons Learned},
  author={Ganguli, Deep and Lovitt, Liane and Kernion, Jackson and Kamal, Amanda and others},
  journal={arXiv preprint arXiv:2209.07858},
  year={2022}
}

@article{irving2018ai,
  title={AI safety via debate},
  author={Irving, Geoffrey and Christiano, Paul and Amodei, Dario},
  journal={arXiv preprint arXiv:1805.00899},
  year={2018}
}

@article{wu2023autogen,
  title={AutoGen: Enabling Next-Gen LLM Applications via Multi-Agent Conversation},
  author={Wu, Qingyun and Bansal, Gagan and Zhang, Jieyu and Wu, Yiran and Li, Beibin and Zhu, Erkang and Jiang, Li and Zhang, Xiaoyun and Zhang, Shaokun and Liu, Jiale and others},
  journal={arXiv preprint arXiv:2308.08155},
  year={2023}
}

@article{yao2022react,
  title={ReAct: Synergizing Reasoning and Acting in Language Models},
  author={Yao, Shunyu and Zhao, Jeffrey and Yu, Dian and Du, Nan and Shafran, Izhak and Narasimhan, Karthik and Cao, Yuan},
  journal={International Conference on Learning Representations},
  year={2023}
}

@article{brundage2020trustworthy,
  title={Toward trustworthy {AI} development: mechanisms for supporting verifiable claims},
  author={Brundage, Miles and Avin, Shahar and Wang, Jasmine and Belfield, Haydn and Krueger, Gretchen and Hadfield, Gillian and Khlaaf, Heidy and Yang, Jingying and Toner, Helen and Fong, Ruth and others},
  journal={arXiv preprint arXiv:2004.07213},
  year={2020}
}

@article{hendrycks2021aligning,
  title={Aligning {AI} with shared human values},
  author={Hendrycks, Dan and Burns, Collin and Basart, Steven and Critch, Andrew and Li, Jerry and Song, Dawn and Steinhardt, Jacob},
  journal={International Conference on Learning Representations},
  year={2021}
}

@article{hubinger2021risks,
  title={Risks from Learned Optimization in Advanced Machine Learning Systems},
  author={Hubinger, Evan and van Merwijk, Chris and Mikulik, Vladimir and Skalse, Joar and Garrabrant, Scott},
  journal={arXiv preprint arXiv:1906.01820},
  year={2021}
}

@article{askell2021general,
  title={A General Language Assistant as a Laboratory for Alignment},
  author={Askell, Amanda and Bai, Yuntao and Chen, Anna and Drain, Dawn and Ganguli, Deep and Henighan, Tom and Jones, Andy and Joseph, Nicholas and Mann, Ben and DasSarma, Nelson and others},
  journal={arXiv preprint arXiv:2112.00861},
  year={2021}
}

@article{bai2022constitutional,
  title={Constitutional {AI}: Harmlessness from {AI} Feedback},
  author={Bai, Yuntao and Kadavath, Saurav and Kundu, Sandipan and Askell, Amanda and Kernion, Jackson and Jones, Andy and Chen, Anna and Goldie, Anna and Mirhoseini, Azalia and McKinnon, Cameron and others},
  journal={arXiv preprint arXiv:2212.08073},
  year={2022}
}

@article{lightman2023verify,
  title={Let's Verify Step by Step},
  author={Lightman, Hunter and Kosaraju, Vineet and Burda, Yuri and Edwards, Harri and Baker, Bowen and Lee, Teddy and Leike, Jan and Schulman, John and Sutskever, Ilya and Cobbe, Karl},
  journal={arXiv preprint arXiv:2305.20050},
  year={2023}
}

@article{zheng2023judging,
  title={Judging LLM-as-a-judge with MT-bench and Chatbot Arena},
  author={Zheng, Lianmin and Chiang, Wei-Lin and Sheng, Ying and Zhu, Siyuan and Wu, Zhanghao and Zhuang, Yonghao and Lin, Zi and Li, Zhuohan and Li, Dacheng and Xing, Eric and others},
  journal={Advances in Neural Information Processing Systems},
  volume={36},
  year={2023}
}

@article{casper2023open,
  title={Open Problems and Fundamental Limitations of Reinforcement Learning from Human Feedback},
  author={Casper, Stephen and Davies, Xander and Shi, Claudia and Gilbert, Thomas Krendl and Scheurer, J{\'e}r{\'e}my and Rando, Javier M and Freedman, Rahul and Korbak, Tomasz and Lindner, David and Frey, Athomas and others},
  journal={arXiv preprint arXiv:2307.15217},
  year={2023}
}

@article{christiano2018supervising,
  title={Supervising strong learners by amplifying weak experts},
  author={Christiano, Paul and Shlegeris, Buck and Amodei, Dario},
  journal={arXiv preprint arXiv:1810.08575},
  year={2018}
}

@article{burns2022discovering,
  title={Discovering Latent Knowledge in Language Models Without Supervision},
  author={Burns, Collin and Ye, Haotian and Klein, Dan and Steinhardt, Jacob},
  journal={arXiv preprint arXiv:2212.03827},
  year={2022}
}

@article{li2023camel,
  title={CAMEL: Communicative Agents for ``Mind'' Exploration of Large Language Model Society},
  author={Li, Guohao and Hammoud, Hasan Abed Al Kader and Itani, Hani and Khizbullin, Dmitrii and Ghanem, Bernard},
  journal={Advances in Neural Information Processing Systems},
  volume={36},
  year={2023}
}

@article{du2023improving,
  title={Improving Factuality and Reasoning in Language Models through Multiagent Debate},
  author={Du, Yilun and Li, Shuang and Torralba, Antonio and Tenenbaum, Joshua B and Mordatch, Igor},
  journal={arXiv preprint arXiv:2305.14325},
  year={2023}
}

@article{firat2024autogpt,
  title={What if {GPT4} Became Autonomous: The {Auto-GPT} Project and Use Cases},
  author={F{\i}rat, Mehmet and Kuleli, Saniye},
  journal={Journal of Emerging Computer Technologies},
  volume={3},
  number={1},
  pages={1--6},
  year={2024},
  note={doi:10.57020/ject.1297961}
}

@article{richards2023langchain,
  title={LangChain: Building Applications with LLMs through Composability},
  author={Richards, Harrison and others},
  journal={GitHub Repository},
  year={2023}
}

@article{wei2023jailbroken,
  title={Jailbroken: How Does {LLM} Safety Training Fail?},
  author={Wei, Alexander and Haghtalab, Nika and Steinhardt, Jacob},
  journal={arXiv preprint arXiv:2307.02483},
  year={2023}
}

@article{zou2023universal,
  title={Universal and Transferable Adversarial Attacks on Aligned Language Models},
  author={Zou, Andy and Wang, Zifan and Kolter, J Zico and Fredrikson, Matt},
  journal={arXiv preprint arXiv:2307.15043},
  year={2023}
}

@article{carlini2023aligned,
  title={Are Aligned Neural Networks Adversarially Aligned?},
  author={Carlini, Nicholas and others},
  journal={Advances in Neural Information Processing Systems},
  year={2023}
}

@book{russell2019human,
  title={Human Compatible: Artificial Intelligence and the Problem of Control},
  author={Russell, Stuart},
  year={2019},
  publisher={Penguin}
}

@book{bostrom2014superintelligence,
  title={Superintelligence: Paths, Dangers, Strategies},
  author={Bostrom, Nick},
  year={2014},
  publisher={Oxford University Press}
}

@article{amodei2016concrete,
  title={Concrete Problems in {AI} Safety},
  author={Amodei, Dario and Olah, Chris and Steinhardt, Jacob and Christiano, Paul and Schulman, John and Man{\'e}, Dan},
  journal={arXiv preprint arXiv:1606.06565},
  year={2016}
}

@article{leike2018scalable,
  title={Scalable agent alignment via reward modeling: a research direction},
  author={Leike, Jan and Krueger, David and Everitt, Tom and Martic, Miljan and Maini, Vishal and Legg, Shane},
  journal={arXiv preprint arXiv:1811.07871},
  year={2018}
}

@article{mazeika2024harmbench,
  title={HarmBench: A Standardized Evaluation Framework for Automated Red Teaming and Robust Refusal},
  author={Mazeika, Mantas and Phan, Long and Yin, Xuwang and Zou, Andy and Wang, Zifan and Mu, Normal and Tong, Eric and Forsyth, Dan and Li, Hang and Urbina, Fabian and others},
  journal={arXiv preprint arXiv:2402.04249},
  year={2024}
}

@inproceedings{wu2025isolategpt,
  author={Wu, Yuhao and Roesner, Franziska and Kohno, Tadayoshi and Zhang, Ning and Iqbal, Umar},
  title={{IsolateGPT}: An Execution Isolation Architecture for {LLM}-Based Agentic Systems},
  booktitle={Network and Distributed System Security Symposium},
  publisher={Internet Society},
  year={2025},
  doi={10.14722/ndss.2025.241131},
  url={https://www.ndss-symposium.org/ndss-paper/isolategpt-an-execution-isolation-architecture-for-llm-based-agentic-systems/}
}

@inproceedings{li2025drift,
  author={Li, Hao and Liu, Xiaogeng and Chiu, Chun and Li, Dianqi and Zhang, Ning and Xiao, Chaowei},
  title={{DRIFT}: Dynamic Rule-Based Defense with Injection Isolation for Securing {LLM} Agents},
  booktitle={Advances in Neural Information Processing Systems},
  volume={38},
  year={2025},
  url={https://proceedings.neurips.cc/paper_files/paper/2025/hash/77f3b26c7907aa27b207df9b9d43f29a-Abstract-Conference.html}
}

@inproceedings{hu2025agentsentinel,
  author={Hu, Haitao and Chen, Peng and Zhao, Yanpeng and Chen, Yuqi},
  title={{AgentSentinel}: An End-to-End and Real-Time Security Defense Framework for Computer-Use Agents},
  booktitle={Proceedings of the 2025 ACM SIGSAC Conference on Computer and Communications Security},
  pages={3535--3549},
  publisher={Association for Computing Machinery},
  year={2025},
  doi={10.1145/3719027.3765064},
  url={https://doi.org/10.1145/3719027.3765064}
}

@inproceedings{li2026ace,
  author={Li, Evan and Mallick, Tushin and Rose, Evan and Robertson, William and Oprea, Alina and Nita-Rotaru, Cristina},
  title={{ACE}: A Security Architecture for {LLM}-Integrated App Systems},
  booktitle={Network and Distributed System Security Symposium},
  publisher={Internet Society},
  year={2026},
  doi={10.14722/ndss.2026.230352},
  url={https://www.ndss-symposium.org/ndss-paper/ace-a-security-architecture-for-llm-integrated-app-systems/}
}

@article{vijayvargiya2025openagentsafety,
  author = {Vijayvargiya, Sanidhya and Soni, Aditya Bharat and Zhou, Xuhui and Wang, Zora Zhiruo and Dziri, Nouha and Neubig, Graham and Sap, Maarten},
  title = {OpenAgentSafety: A Comprehensive Framework for Evaluating Real-World AI Agent Safety},
  journal = {arXiv preprint arXiv:2507.06134},
  year = {2025}
}

@article{debenedetti2024agentdojo,
  author = {Debenedetti, Edoardo and Zhang, Jie and Balunovi{\'c}, Mislav and Beurer-Kellner, Luca and Fischer, Marc and Tram{\`e}r, Florian},
  title = {AgentDojo: A Dynamic Environment to Evaluate Prompt Injection Attacks and Defenses for LLM Agents},
  journal = {arXiv preprint arXiv:2406.13352},
  year = {2024}
}

@article{hu2022lora,
  author = {Hu, Edward J. and Shen, Yelong and Wallis, Phillip and Allen-Zhu, Zeyuan and Li, Yuanzhi and Wang, Shean and Chen, Weizhu},
  title = {LoRA: Low-Rank Adaptation of Large Language Models},
  journal = {arXiv preprint arXiv:2106.09685},
  year = {2021}
}

@article{qwen3,
  author = {{Qwen Team}},
  title = {Qwen3 Technical Report},
  journal = {arXiv preprint arXiv:2505.09388},
  year = {2025}
}

@misc{granite4,
  author = {{IBM Granite}},
  title = {Granite-4.0-1B Model Card},
  howpublished = {\url{https://huggingface.co/ibm-granite/granite-4.0-1b}},
  year = {2025}
}

\appendix
\section{Artifact and Reproducibility Map}\label{sec:evidence}

This appendix maps the mechanisms in Section~\ref{sec:implementation} and the empirical results in Section~\ref{sec:experiments} to their retained artifacts and verification levels. The companion artifact package provides an independent rescoring entry point, offline contract tests for Argus Kernel, and a complete data inventory document. Table~\ref{tab:evidence-map} summarizes the artifact category and the verification scope for each reported component.

Retained assets define clear boundaries between metric verification and full experimental retraining. The companion package retains enough data to execute all 244 Argus Kernel contract tests offline. It also supports full metric recomputation directly from retained SG-Bench item predictions. In addition, readers can check the fixed policy distillation summaries and blind audit counts against a 16 file integrity manifest. By contrast, the release omits several large intermediate assets required to retrain models from raw sources. Specifically, the archive omits raw OpenAgentSafety source trees, OpenAgentSafety item predictions, and raw run logs from the architectural suites. It also omits training splits, sealed test inputs, scratch directories, and trained adapter checkpoints from the external supervision studies. Readers can therefore verify core enforcement behavior and recomputed benchmark tables directly, while treating omitted checkpoints as a boundary on full training reproduction.

\end{document}